\pdfoutput=1
\RequirePackage{fix-cm}
\documentclass[10pt,letterpaper]{article}
\usepackage{iftex}
\ifPDFTeX
  \usepackage[utf8]{inputenc}
\else
  \AtBeginDvi{}
\fi
\PassOptionsToPackage{dvipsnames,table}{xcolor}
\usepackage[hmargin=.75in,vmargin=.8in,columnsep=.26in]{geometry}
\usepackage{newtxtext}
\usepackage[T1]{fontenc}
\usepackage[numbers,sort&compress]{natbib}
\usepackage{microtype}
\usepackage{graphicx}
\usepackage{subcaption}
\usepackage{booktabs}
\usepackage{amsmath,amssymb,amsthm,mathtools,bm}
\DeclareFontFamily{OMX}{cmex}{}
\DeclareFontShape{OMX}{cmex}{m}{n}{<-> cmex10}{}
\usepackage{multirow,array,tabularx,colortbl}
\usepackage{enumitem}
\usepackage{xspace}
\usepackage{algorithm,algorithmic}
\usepackage{placeins}
\usepackage{titlesec}
\titleformat*{\section}{\Large\bfseries\raggedright}
\titleformat*{\subsection}{\large\bfseries\raggedright}
\usepackage{balance}
\usepackage{tikz}
\usetikzlibrary{arrows.meta,positioning,calc,decorations.text}
\definecolor{wagiblue}{rgb}{0.21,0.49,0.74}
\usepackage[breaklinks,colorlinks,allcolors=wagiblue]{hyperref}
\usepackage[capitalize]{cleveref}
\crefname{appendix}{Appendix}{Appendices}
\Crefname{appendix}{Appendix}{Appendices}
\crefname{equation}{Eq.}{Eqs.}
\Crefname{equation}{Eq.}{Eqs.}
\crefname{section}{Sec.}{Secs.}
\Crefname{section}{Section}{Sections}
\allowdisplaybreaks[1]

\definecolor{rdTeal}{HTML}{126C68}
\definecolor{rdRust}{HTML}{9E4F31}
\definecolor{rdInk}{HTML}{202E36}
\definecolor{rdGray}{HTML}{53626B}
\definecolor{rdGrid}{HTML}{D6DEE0}
\definecolor{rdTint}{HTML}{E6F2EF}
\definecolor{rdPale}{HTML}{F9EDE7}
\definecolor{caseblue}{RGB}{42, 91, 160}
\definecolor{casebg}{RGB}{246, 248, 252}
\definecolor{caseborder}{RGB}{180, 195, 220}
\definecolor{paperblue}{HTML}{1F77B4}
\definecolor{paperred}{HTML}{D62728}
\definecolor{deepred}{HTML}{B22222}
\definecolor{softred}{HTML}{C44E52}
\definecolor{paperorange}{HTML}{E67E22}
\definecolor{papergreen}{HTML}{2A9D8F}
\definecolor{paperpurple}{HTML}{7B61FF}
\definecolor{papergray}{HTML}{7F7F7F}
\definecolor{deltaGray}{gray}{0.45}
\definecolor{colSky}{RGB}{135,206,235}
\definecolor{groupShade}{RGB}{238,238,238}
\definecolor{flowBlue}{HTML}{E6F3FA}
\definecolor{flowBand}{HTML}{EEF1F5}

\providecommand{\best}[1]{\textbf{#1}}
\providecommand{\second}[1]{\underline{#1}}
\providecommand{\dt}[1]{\textcolor{deltaGray}{\scriptsize #1}}
\providecommand{\dtbest}[1]{\textcolor{rdInk}{\scriptsize\textbf{#1}}}
\providecommand{\dtsec}[1]{\textcolor{deltaGray}{\scriptsize\underline{#1}}}
\newcommand{\tblband}[1]{\colorbox{flowBand}{\textit{\textbf{#1}}}}

\DeclareMathOperator{\Cov}{Cov}

\DeclareMathOperator{\RMS}{RMS}
\DeclareMathOperator{\tr}{tr}

\DeclareMathOperator{\diag}{diag}

\def\E{\mathbb{E}}
\def\R{\mathbb{R}}
\def\vc{{\bm{c}}}
\def\vv{{\bm{v}}}
\def\vx{{\bm{x}}}
\def\vy{{\bm{y}}}
\def\vz{{\bm{z}}}
\def\vq{{\bm{q}}}
\def\vg{{\bm{g}}}
\newcommand{\vomega}{\bm{\omega}}
\newcommand{\gcal}{\vg_{\mathrm{cal}}}
\newcommand{\dparam}{d_{\mathrm{param}}}
\newcommand{\dsub}{d_{\mathrm{sub}}}
\newcommand{\rmix}{r_{\mathrm{mix}}}
\newcommand{\nstep}{N_{\mathrm{step}}}
\newcommand{\Bspec}{\bm B_{\mathrm{sp}}}
\def\vu{{\bm{u}}}
\def\vepsilon{{\bm{\epsilon}}}
\def\rmI{{\mathbf{I}}}
\def\gN{{\mathcal{N}}}

\newcommand{\ours}{FlowDice\xspace}

\AtBeginDocument{%
  \ifdefined\pdfstringdefDisableCommands
    \pdfstringdefDisableCommands{%
      \def\ours{FlowDice}%
    }%
  \fi
}

\AtBeginDocument{%
  \setlength{\abovedisplayskip}{7pt plus 2pt minus 2pt}%
  \setlength{\belowdisplayskip}{7pt plus 2pt minus 2pt}%
}

\theoremstyle{plain}
\newtheorem{theorem}{Theorem}[section]
\newtheorem{proposition}[theorem]{Proposition}

\theoremstyle{definition}

\theoremstyle{remark}

\input{frontmatter-style}

\title{Rolling the Dice in Parameter Space:\\
  Backpropagation-Free Alignment of Flow Models}
\newcommand{\affmark}[1]{\textsuperscript{\normalfont #1}}
\author{%
  Ruoyu Wang\affmark{1,*}\quad
  Hao Zhong\affmark{2,*}\quad
  Yanming Yang\affmark{1}\\
  Jiahao Tian\affmark{1}\quad
  Chunhua Shen\affmark{2}\quad
  Chi Zhang\affmark{1,\textdagger}\\[0.4em]
  {\small
    \affmark{1}AGI Lab, Westlake University\quad
    \affmark{2}Zhejiang University}%
}
\newcommand{\authornotes}{%
  \footnotetext[1]{Ruoyu Wang and Hao Zhong contributed equally.}%
  \footnotetext[2]{Chi Zhang is the corresponding author.}%
}
\hypersetup{pdfauthor={Ruoyu Wang, Hao Zhong, Yanming Yang, Jiahao Tian, Chunhua Shen, Chi Zhang}}

\date{\textbf{Code:} \urlstyle{same}\url{https://github.com/Westlake-AGI-Lab/FlowDice}}
\hypersetup{
  pdftitle={Rolling the Dice in Parameter Space: Backpropagation-Free Alignment of Flow Models},
  pdfkeywords={Flow matching, few-step generation, evolution strategies, backpropagation-free alignment}
}

\begin{document}
\raggedbottom
\begingroup
\renewcommand{\thefootnote}{\fnsymbol{footnote}}
\twocolumn[{%
  \makeagilabfrontmatter{%
    \begin{abstract}
      Reward-based fine-tuning of text-to-image flow models typically relies on backpropagation through the generator.
We introduce \ours{}, a method for aligning billion-parameter generators using forward passes alone.
Holding the prompt and initial noise fixed, \ours{} perturbs the weights in opposite directions and uses the reward difference between the two resulting images to estimate an update.
To find useful updates with just a few dozen probes, we restrict the search to the leading singular subspaces of the pretrained weight matrices.
We calibrate the perturbation scale for each tensor by measuring its effect on the predicted flow velocity.
In our main DrawBench comparison, \ours{} achieves the highest aggregate reward on SD3.5-Medium at both four and 40 sampling steps.
In the four-step setting, \ours{} uses 44\% of the H200 GPU-hours required to train RTDMD.
On 5.6B-parameter FLUX.3, optimizing HPSv3++ alone also improves seven of the eight held-out metrics.

    \end{abstract}%
  }%
}]
\authornotes
\endgroup
\suppressfloats[t]
\linespread{1.05}\selectfont

\section{Introduction}
\label{sec:intro}

\begin{figure}[t]
\centering
\includegraphics[width=\linewidth]{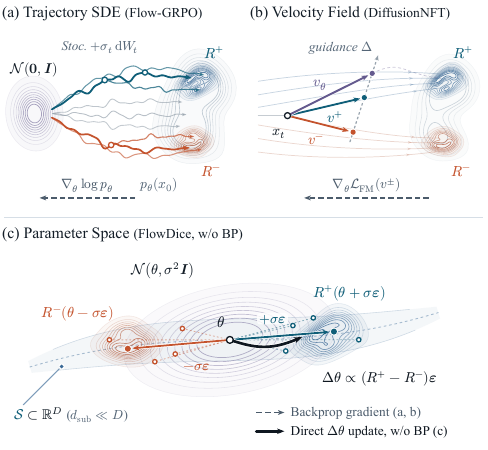}
\caption[Learning by comparing weight perturbations]{\textbf{\ours{} learns by comparing weight perturbations.}
\textbf{(a)} Flow-GRPO differentiates trajectory log probabilities.
\textbf{(b)} DiffusionNFT regresses velocity targets.
\textbf{(c)} \ours{} scores images from opposite perturbations of a spectral adapter and updates its coefficients using forward passes alone.}
\label{fig:teaser}
\end{figure}

\input{fig/Method_overview}

Reward-based methods for aligning text-to-image models typically rely on backpropagation through the generator~\citep{liu2025flow,zheng2025diffusionnft,wang2026flowbp,xu2023imagereward}.
Storing or recomputing activations for the backward pass is particularly costly for billion-parameter models.

\par\vspace{6pt}\noindent\parbox{\linewidth}{\centering\emph{Can we align flow models using forward passes alone?}}\par\vspace{6pt}

With prompts and initial noise fixed, opposite weight perturbations produce a pair of images whose scores reveal which direction improves reward (\cref{fig:teaser}). Evolution strategies use these comparisons to estimate an update~\citep{salimans2017evolution}, an approach also explored for language models~\citep{malladi2023mezo,esatscale2025,eggroll2025}. The obstacle is the signal-to-noise ratio (SNR) of a few probes in millions of dimensions. A smaller search space makes the projected gradient easier to estimate, but the update can only follow the part of the gradient that lies in that space. For a uniformly random subspace and exact directional derivatives, these effects cancel in expected squared alignment (Proposition~\ref{prop:ambient_invariance}).

Can the frozen weights tell us where to search before we query the reward? We form a basis from the leading left and right singular vectors of each weight matrix. In a controlled flow model, this \emph{pretrained singular subspace} captures about $70\times$ as much of the squared reward gradient norm as a random basis of equal size (\cref{fig:subspace_analysis}). We also differentiate a CLIP reward through four steps of distilled SD3.5-Medium. Across four pairs of training prompts, the pretrained basis retains $5.6$ to $9.8$ times the expected fraction for matched random bases (\cref{sec:diagnosis:asymmetry}). 

Even within a compact spectral basis, equal parameter displacements affect the flow velocity unevenly across tensors, so a uniform step size dictated by the most sensitive layers stalls exploration elsewhere. Before training, \ours{} estimates each tensor's relative velocity response on cached rollout states to set per-tensor probe scales via pure-forward \emph{velocity-sensitivity calibration}. Local updates then combine orthogonal antithetic votes in these calibrated coordinates under a velocity-drift gate (\cref{fig:method}), while cold-reference guards and periodic multi-node line search sustain stable ascent on one frozen backbone (\cref{sec:method}).

On SD3.5-Medium, \ours{} achieves the highest aggregate reward at both four and 40 sampling steps (\cref{fig:compute_and_flux3,tab:main_fewstep}). At four steps, it leads on seven of nine metrics using 44\% of RTDMD's training budget. At 40 steps and matched H200 compute, it outperforms FlowGRPO Fast, GRPO-Guard and DiffusionNFT on HPSv2.1, CLIP and DeQA. On 5.6B-parameter FLUX.3, optimizing HPSv3++ also improves seven of the eight remaining metrics.

Our contributions are summarized as follows.
\begin{itemize}[leftmargin=*,itemsep=0.5pt,topsep=1pt,beginpenalty=10000]
\item \textbf{Search space and gradient capture.} We derive the alignment limit for random subspaces and measure how much of the reward gradient pretrained singular vectors retain.
\item \textbf{Calibrated forward-only alignment (\ours{}).} We pair mergeable spectral coordinates with pure-forward velocity calibration, orthogonal antithetic voting, drift gating, and multi-node line search on one frozen DiT.
\item \textbf{Backpropagation-free alignment at scale.} \ours{} leads on aggregate reward for both distilled and base SD3.5-Medium and scales to 5.6B-parameter FLUX.3.
\end{itemize}

\section{Related Work}
\label{sec:related}

\noindent\textbf{Aligning diffusion and flow models.}
Training can use preference pairs~\citep{wallace2024diffusiondpo,yang2024d3po}, reward-weighted policy gradients~\citep{fan2023dpok,black2024training,liu2025flow,xue2025dancegrpo,li2025mixgrpo}, or matching losses on scored images~\citep{zheng2025diffusionnft,xue2026awm,wan2026diffusionart}.
Optimal control yields both training objectives~\citep{domingo2025adjoint,bergmeister2026ram} and guidance rules for sampling~\citep{wang2026vog}.
Differentiable rewards allow backpropagation through sampling steps~\citep{xu2023imagereward,prabhudesai2023alignprop,clark2024directly,wu2024drtune,liang2026leapalign,wang2026flowbp}.
Few-step methods adapt average-velocity generators~\citep{huang2026meanflownft,tang2026meanflowadvantage} or extend distribution matching~\citep{yin2024one,yin2024improved} to incorporate rewards~\citep{huang2026rtdmd,fan2026rdm,luo2026tdmr1}.
Paired rollouts can guide velocity updates by varying the sampling noise~\citep{mcallister2026fdfo} or perturbing the predicted velocity~\citep{yan2026ridex}.
\ours{} perturbs the generator weights and uses the reward difference to update them directly, without backpropagation or a teacher.

\noindent\textbf{Forward-only search.}
Evolution strategies (ES) and other zeroth-order methods estimate updates from function evaluations~\citep{salimans2017evolution,malladi2023mezo,esatscale2025,eggroll2025}.
Surrogate gradients and past estimates can guide the search~\citep{maheswaranathan2019guided,choromanski2019asebo}. Several methods restrict probes to low-rank subspaces~\citep{chen2025lozo,yu2025subzero,song2026rozo,tong2026adasubzo,yang2026structzo}.
For diffusion models, forward-only search can optimize noise at inference time~\citep{yeh2025demon,jajal2025evolutionary} or text embeddings for personalization~\citep{zoodip2025}.
We optimize a shared set of generator weights across prompts.

\noindent\textbf{Choosing adaptation coordinates.}
LoRA learns low-rank factors~\citep{hu2022lora}, which can be initialized from pretrained weights or gradients~\citep{meng2024pissa,wang2024loraga}.
In diffusion models, SVDiff tunes singular values~\citep{han2023svdiff}, while activation steering shifts block outputs~\citep{meral2026activation}.
Other adapters tune singular vectors~\citep{zhang2024spectral} or learn coefficients on pairs of frozen singular vectors~\citep{balazy2024loraxs,lingam2024svft}.
For language models, ESSA and MobileSpec use forward evaluations to optimize singular values of LoRA factors and pretrained weight blocks, respectively~\citep{korotyshova2026essa,tan2026mobilespec}.
We study how the choice of basis affects gradient recovery at a fixed probe budget and use flow velocity to calibrate probes and limit updates.

\section{Preliminaries}
\label{sec:prelim}

\noindent\textbf{From flow velocity to image reward.}
For a clean sample $\vx_0$ and noise $\vz\sim\gN(\mathbf 0,\rmI)$, the linear interpolation $\vx_t=(1-t)\vx_0+t\vz$ has velocity $\vz-\vx_0$.
Flow matching trains a field $\vv_\theta(\vx_t,t,\vc)$ to predict this velocity given a prompt $\vc$~\citep{liu2023flow,lipman2023flow,esser2024scaling}.
The sampler takes $\nstep$ steps from $t_0=1$ to $t_{\nstep}=0$.

\noindent For example, with $\Delta t_j=t_{j+1}-t_j<0$, Euler~sampling~gives
\begin{equation}
\label{eq:prelim_euler}
 \vx_{t_{j+1}}=\vx_{t_j}+\Delta t_j\,\vv_\theta(\vx_{t_j},t_j,\vc).
\end{equation}
Let $G_\theta(\vc,\vz)$ denote the decoded image after these steps, with $\vz$ including any additional sampling noise.
For a scalar image reward $R$, we seek to maximize $J(\theta)=\E_{\vc,\vz}[R(G_\theta(\vc,\vz),\vc)]$.
The reward observes only the final image, although the same weights affect every step.

\noindent\textbf{Estimating an update from pairs.}
Gaussian ES~\citep{salimans2017evolution} smooths the objective over $\dparam$ parameters as $J_\sigma(\theta)=\E_{\vepsilon}[J(\theta+\sigma\vepsilon)]$, with $\vepsilon\sim\gN(\mathbf 0,\rmI_{\dparam})$.
Let $\bar R(\theta)$ be the mean reward on a batch of $P$ prompt and noise pairs.
Evaluating both signs of each of $K$ independent directions on this same batch gives an estimator of $\nabla J_\sigma$,
\begin{equation}
\label{eq:prelim_es}
 \hat{\vg}=\frac{1}{K}\sum_{k=1}^K
 \frac{\bar R(\theta+\sigma\vepsilon_k)-\bar R(\theta-\sigma\vepsilon_k)}
 {2\sigma}\,\vepsilon_k .
\end{equation}
Sharing the batch cancels each prompt's baseline score in the difference.
Increasing $P$ averages over more prompts, while increasing $K$ explores more directions. Both consume the same budget of $2KP$ images.

\section{\ours{}}
\label{sec:method}

\ours{} freezes the pretrained weights and learns adapter coefficients $\theta$.
We first ask how to choose the adapter's search space without querying the reward.
Within that space, paired rollouts determine the update direction and flow velocity sets the scale of both exploration and accepted steps (\cref{fig:method}).

\subsection{Where Does the Reward Gradient Lie?}
\label{sec:diagnosis:barrier}
\label{sec:diagnosis:asymmetry}
\label{sec:method:spectral}

\input{fig/Subspace_analysis}

\noindent\textbf{Two sources of estimation error.}
For a locally linear reward in $\dparam$ coordinates, let $\vg$ and $\mathbf C$ be the mean and covariance of the per-example gradient.
We sample $K$ i.i.d.\ standard Gaussian probes independently of a shared batch of $P$ i.i.d.\ examples.
For the estimator in \cref{eq:prelim_es}, \cref{app:proofs:zo} gives the mean squared error over probes and batches,
\begingroup
\small
\begin{equation}
\label{eq:zo_mse}
 \E\|\hat\vg-\vg\|_2^2
 =\frac{\dparam+1}{K}\|\vg\|_2^2
 +\left(1+\frac{\dparam+1}{K}\right)\frac{\tr(\mathbf C)}{P}.
\end{equation}
\endgroup
The first term reflects the limited probe budget and the second reflects variation across examples.
For a uniform orthogonal frame scaled by $\sqrt{\dparam}$, both factors $(\dparam+1)/K$ become $\dparam/K-1$. At $K=\dparam$, only batch noise remains.
In our SD3.5-Medium pilot, 32 probes had to cover 2.16 million LoRA output coefficients in one block.

\noindent\textbf{What is lost by reducing dimension?}
Let $\vg_{\mathrm{amb}}\in\R^D$ be a fixed nonzero gradient in the full weight space.
For a subspace $\mathcal S$ of dimension $\dsub$ with orthonormal basis $\bm Q\in\R^{D\times\dsub}$, the projected gradient is $\vg_{\mathcal S}=\bm Q^\top\vg_{\mathrm{amb}}$.
Write $\kappa(\mathcal S)=\|\vg_{\mathcal S}\|_2/\|\vg_{\mathrm{amb}}\|_2$.
Its square is the fraction of the squared gradient norm retained by the subspace.

\begin{proposition}[Alignment under random projection]
\label{prop:ambient_invariance}
For nonzero $\hat\vq$ and $\vg_{\mathcal S}$, the induced weight update satisfies
\begin{equation}
\label{eq:main_ambient_factor}
 \cos(\bm Q\hat\vq,\vg_{\mathrm{amb}})
 =\cos(\hat\vq,\vg_{\mathcal S})\,\kappa(\mathcal S).
\end{equation}
For the linear reward with exact directional derivatives, let $\hat\vq$ be the estimate from $K\le\dsub$ uniformly random orthogonal probes in $\mathcal S$. Then
\begin{equation}
\label{eq:ambient_squared}
 \E\!\left[\cos^2(\bm Q\hat\vq,\vg_{\mathrm{amb}})\mid\mathcal S\right]
 =\frac{K}{\dsub}\,\kappa^2(\mathcal S).
\end{equation}
If $\mathcal S$ is itself uniform and independent of the gradient, the unconditional expectation is $K/D$.
\end{proposition}

\begin{proof}
The first identity follows from $\bm Q^\top\bm Q=\rmI_{\dsub}$.
The estimate is proportional to $\bm\Pi_K\vg_{\mathcal S}$, where $\bm\Pi_K$ projects onto the probe span.
Its squared cosine with $\vg_{\mathcal S}$ equals $\|\bm\Pi_K\vg_{\mathcal S}\|_2^2/\|\vg_{\mathcal S}\|_2^2$, with expectation $K/\dsub$ by rotational symmetry.
The same symmetry gives $\E[\kappa^2]=\dsub/D$ for a uniform subspace.
\end{proof}

A fixed subspace outperforms the random baseline exactly when $\kappa^2(\mathcal S)>\dsub/D$. At fixed $K$, \cref{eq:ambient_squared} ranks subspaces by gradient energy per direction.

\noindent\textbf{A basis from pretrained weights.}
We choose the basis before observing any rewards.
For a frozen layer $\vy=\vx_{\rm in}\bm W^\top$, take the leading $r$ singular triplets $\bm U_r,\bm\Sigma_r,\bm V_r$ of $\bm W$.
When $\E[\vx_{\rm in}^\top\vx_{\rm in}]=\rmI$, the mean squared output along each left singular vector equals its squared singular value.
The leading modes thus carry the most output energy under this assumption. Whether they also capture the reward gradient is an empirical question.

\begin{figure}[t]
\centering
\resizebox{\linewidth}{!}{%
\begin{tikzpicture}[x=1cm,y=1cm,font=\rmfamily\scriptsize]
\begin{scope}[shift={(0.00, 0.00)}]
  \node[anchor=west,font=\rmfamily\bfseries\footnotesize,text=rdInk] at (-0.05,3.22) {(a) Spectral matrix $\Bspec\in\R^{r\times r}$};
  \node[anchor=west,font=\rmfamily\scriptsize,text=rdGray] at (-0.05,2.90) {$r{=}256$, $\rmix{=}48$, $\dparam{=}2{,}560$};

  \def\S{2.42}
  \def\K{0.80}
  \fill[rdGrid!25] (0.55,0.22) rectangle (0.55+\S,0.22+\S);
  \draw[rdInk!75,line width=0.6pt] (0.55,0.22) rectangle (0.55+\S,0.22+\S);

  \fill[rdTeal!35] (0.55,0.22+\S) -- (0.55+0.13,0.22+\S) -- (0.55+\S,0.22+0.13) -- (0.55+\S,0.22) -- (0.55+\S-0.13,0.22) -- (0.55,0.22+\S-0.13) -- cycle;
  \draw[rdTeal,line width=1.15pt] (0.55,0.22+\S) -- (0.55+\S,0.22);

  \fill[rdTeal!80,opacity=0.88] (0.55,0.22+\S-\K) rectangle (0.55+\K,0.22+\S);
  \draw[rdInk,line width=0.65pt] (0.55,0.22+\S-\K) rectangle (0.55+\K,0.22+\S);
  \node[text=white,font=\rmfamily\bfseries\scriptsize] at (0.55+\K/2,0.22+\S-\K/2) {$\bm M$};

  \node[text=rdTeal,font=\rmfamily\bfseries\scriptsize,anchor=south west] at (1.56,1.60) {$\diag(\bm s)$};
  \node[text=rdGray,font=\rmfamily\fontsize{6.2}{7.0}\selectfont,anchor=north east] at (0.55+\S-0.10,0.22+\S-0.12) {$0$};
  \node[text=rdGray,font=\rmfamily\fontsize{6.2}{7.0}\selectfont,anchor=south west] at (0.55+0.14,0.22+0.12) {$0$};

  \draw[rdGray,line width=0.45pt] (0.55,0.10) -- (0.55+\S,0.10);
  \draw[rdGray,line width=0.45pt] (0.55,0.06) -- (0.55,0.14) (0.55+\S,0.06) -- (0.55+\S,0.14);
  \node[below,text=rdGray,font=\rmfamily\fontsize{6.2}{7.0}\selectfont] at (0.55+\S/2,0.06) {$r{=}256$ singular modes ($\bm V_r,\bm U_r$)};

  \draw[rdTeal,line width=0.5pt] (0.43,0.22+\S-\K) -- (0.43,0.22+\S);
  \draw[rdTeal,line width=0.5pt] (0.39,0.22+\S-\K) -- (0.47,0.22+\S-\K) (0.39,0.22+\S) -- (0.47,0.22+\S);
  \node[left,text=rdTeal,font=\rmfamily\fontsize{6.2}{7.0}\selectfont] at (0.38,0.22+\S-\K/2) {$48$};

  \node[anchor=north west,text=rdTeal,font=\rmfamily\fontsize{6.0}{6.8}\selectfont,fill=rdTint,rounded corners=1.2pt,inner sep=1.4pt] at (1.42,2.48) {leading modes};
\end{scope}

\begin{scope}[shift={(5.30, 0.22)}]
  \node[anchor=west,font=\rmfamily\bfseries\footnotesize,text=rdInk] at (-0.82,3.00) {(b) Velocity-sensitivity calibration $\bm S$};
  \node[anchor=west,font=\rmfamily\scriptsize,text=rdGray] at (-0.82,2.68) {$S_\iota{=}1/\max(\hat{\nu}_\iota,10^{-6})$ (2 probes/tensor)};

  \def\Wb{4.25}
  \def\Hb{2.22}

  \foreach \yv/\yl in {0.0/{0}, 1.0/{1$\times$}, 2.0/{2$\times$}}{
    \pgfmathsetmacro{\yy}{\Hb * (\yv / 2.35)}
    \draw[rdGrid,line width=0.45pt] (0,\yy) -- (\Wb,\yy);
    \node[left,text=rdGray,font=\rmfamily\fontsize{6.1}{6.9}\selectfont] at (-0.06,\yy) {\yl};
  }
  \pgfmathsetmacro{\ytarg}{\Hb * (1.0 / 2.35)}
  \draw[rdTeal,line width=0.75pt,densely dashed] (0,\ytarg) -- (\Wb,\ytarg);
  \node[anchor=south east,text=rdTeal,font=\rmfamily\fontsize{5.8}{6.6}\selectfont,fill=white,inner sep=0.6pt] at (\Wb-0.02,\ytarg+0.12) {balanced drift};

  \draw[rdInk,line width=0.55pt] (0,0) -- (\Wb,0);
  \draw[rdInk,line width=0.55pt] (0,0) -- (0,\Hb);
  \node[rotate=90,text=rdGray,font=\rmfamily\fontsize{6.2}{7.0}\selectfont] at (-0.72,\Hb/2) {Rel.\ velocity shift $\sqrt{\bar{\mathcal D}_\iota}$};

  \foreach \i/\lbl/\rawv in {
    0/{Context}/2.05,
    1/{FFN}/1.48,
    2/{V/Out}/0.68,
    3/{Q/K}/0.32
  }{
    \pgfmathsetmacro{\bx}{0.18 + \i * 1.01}
    \pgfmathsetmacro{\hraw}{\Hb * (\rawv / 2.35)}
    \pgfmathsetmacro{\hcal}{\Hb * (1.00 / 2.35)}
    \fill[rdRust!75,opacity=0.82,rounded corners=0.8pt] (\bx,0) rectangle (\bx+0.34,\hraw);
    \fill[rdTeal,opacity=0.88,rounded corners=0.8pt] (\bx+0.38,0) rectangle (\bx+0.72,\hcal);
    \node[below,text=rdInk,font=\rmfamily\fontsize{6.0}{6.8}\selectfont] at (\bx+0.36,-0.04) {\lbl};
  }

  \fill[white,opacity=0.94] (1.92,1.62) rectangle (4.20,2.20);
  \draw[rdGrid,line width=0.4pt] (1.92,1.62) rectangle (4.20,2.20);
  \fill[rdRust!75,opacity=0.85,rounded corners=0.5pt] (2.02,1.95) rectangle (2.26,2.11);
  \node[anchor=west,text=rdInk,font=\rmfamily\fontsize{5.9}{6.7}\selectfont] at (2.34,2.03) {Uncalibrated};
  \fill[rdTeal,opacity=0.90,rounded corners=0.5pt] (2.02,1.70) rectangle (2.26,1.86);
  \node[anchor=west,text=rdTeal,font=\rmfamily\bfseries\fontsize{5.9}{6.7}\selectfont] at (2.34,1.78) {Calibrated};

  \node[below,text=rdGray,font=\rmfamily\fontsize{6.2}{7.0}\selectfont] at (\Wb/2,-0.34) {Adapted tensor groups (schematic)};
\end{scope}
\end{tikzpicture}}
\caption{\textbf{Calibration reduces the probe radius for sensitive tensors.}
\textbf{(a)} The adapter scales individual singular modes and mixes the leading modes.
\textbf{(b)} The bars illustrate the intended effect of inverse sensitivity scaling on velocity changes.}
\label{fig:spectral_gate}
\end{figure}
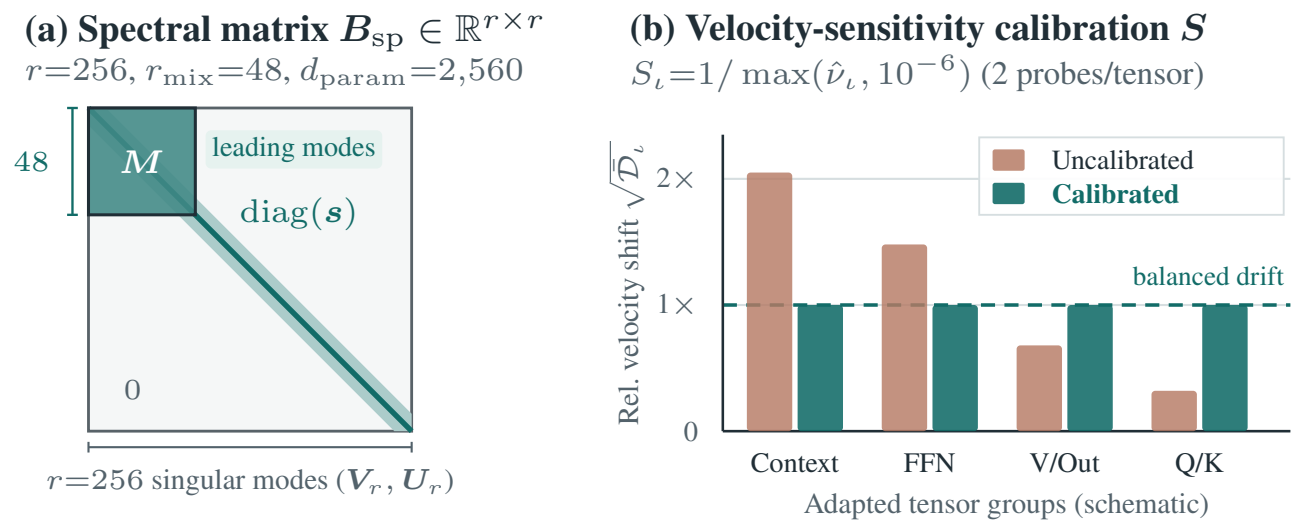

We scale each mode by $s_i$ and mix the first $\rmix$ modes with $\bm M\in\R^{\rmix\times\rmix}$ (\cref{fig:spectral_gate}a).
Let $\bm F$ contain the first $\rmix$ columns of $\rmI_r$. At sampler call $j$, the adapter adds a correction scaled by $a_j$,
\begin{equation}
\label{eq:spectral_update}
\begin{aligned}
 \Bspec &= \diag(\bm s)+\bm F\bm M\bm F^\top,\\
 \Delta\vy_j &= a_j\,(\vx_{\rm in}\bm V_r)\Bspec\bm\Sigma_r\bm U_r^\top .
\end{aligned}
\end{equation}
Both $\bm s$ and $\bm M$ start at zero and contribute to the first $\rmix$ diagonal entries of $\Bspec$. With positive retained singular values, the $\dparam=r+\rmix^2$ coefficients per matrix therefore span $\dsub=\dparam-\rmix$ independent weight directions.
Singular values and tensor scales determine how strongly we probe each direction (\cref{app:proofs:prior}).
For constant $a_j$, we can merge $a_j\bm U_r\bm\Sigma_r\Bspec^\top\bm V_r^\top$ into $\bm W$ once. \Cref{app:proofs:voting} gives the training schedule for $a_j$.

\noindent\textbf{Gradient capture in a controlled model.}
We measure $\kappa^2$ by backpropagating a target-arc reward through four sampler calls of a four-block MMDiT of width 128 (\cref{fig:subspace_analysis,app:ledger:toy}).
At initialization, the pretrained basis retains 15.62\% of the squared gradient norm versus 0.223\% for a fixed random basis of the same dimension ($70\times$, \cref{tab:response_split}).
With equal mean squared weight displacement, the pretrained basis produces $17.29\times$ as much mean squared output change in the linearized model. The fraction of this change along the reward gradient in output space is $4.05\times$ as large (\cref{eq:sensitivity_split}).

With 32 probes per block, the two bases yield nearly identical cosines in adapter coordinates (0.240 and 0.241), yet their weight-space cosines differ by an order of magnitude (0.104 and 0.0095).
Adding mixing to diagonal scaling lowers the initial weight-space cosine from 0.135 to 0.104 but raises reward after 100 forward-only updates from 0.829 to 0.870.

\noindent\textbf{Gradient capture in a text-to-image model.}
At initialization, we differentiate the mean CLIP reward for each of four prompt pairs through the decoder and all four Euler steps of distilled SD3.5-Medium.
For each of the 283 adapted matrices, we compute the gradient energy retained by the pretrained basis and the expected energy for a random basis of equal dimension. We sum each quantity across matrices (\cref{app:ledger:sd_capture}).
The pretrained basis retains \textbf{0.472\%} of the squared gradient norm on average, versus \textbf{0.0668\%} in expectation for the random bases ($7.1\times$, \cref{fig:subspace_analysis}i).
The advantage holds for every prompt pair ($5.6$--$9.8\times$) and extends to at least 270 of the 283 matrices per pair.
Capture stays below 1\%. \Cref{eq:three_factor} separates the effects of probe coverage, capture and batch noise.

\subsection{From Paired Images to an Update}
\label{sec:method:pushforward}

\noindent\textbf{Paired rollouts.}
We cycle through groups of transformer blocks. At update $n$, the active group has $\dparam$ coefficients.
We use QR factorization to draw $K$ orthogonal probes~\citep{choromanski2018structured} and scale each to unit root mean square (RMS), so $\|\vepsilon_k\|_2=\sqrt{\dparam}$.
For large groups we concatenate independently drawn tensor-wise frames.
The diagonal operator $\bm S$ scales each tensor $\iota$ by $S_\iota$ (\cref{sec:method:es}), giving the candidates
\begin{equation}
\label{eq:antithetic_candidates}
 \theta_{n,k}^{\pm}=\theta_n\pm\sigma_n\bm S\vepsilon_k .
\end{equation}
All $2K$ candidates use the same $P$ prompts and noise streams. Each generates its own trajectory.
The terminal score difference captures the joint effect of the perturbation across all sampling steps (\cref{app:proofs:flow_structure}).

\noindent\textbf{Combining scorers.}
We estimate each scorer's reliability from the agreement of its paired differences on two halves of the prompt batch.
For each prompt we standardize the reliability-weighted sum across candidates, then average over prompts and subtract a penalty for deviation from the initial generator.
The difference in these fitness values gives one vote per direction.
If the vote vector opposes the vector of mean CLIP differences, we project out the conflicting component (\cref{app:proofs:voting}).
The resulting votes $\vomega=(\omega_1,\ldots,\omega_K)^\top$ determine the direction. With a target RMS step $\rho_n$, the proposal without momentum is
\begin{equation}
\label{eq:flowdice_update}
 \vq_n=\sum_{k=1}^K \omega_k\vepsilon_k,
 \qquad \Delta\theta_n^{(0)}=\rho_n\bm S\frac{\vq_n}{\RMS(\vq_n)} .
\end{equation}
We skip a zero direction. RMS normalization cancels any common positive factor in the votes, so $\sigma_n$ sets the probe radius and $\rho_n$ sets the step size.
With momentum, we exponentially average the unit-RMS directions and normalize the average again before applying $\rho_n\bm S$ to obtain $\Delta\theta_n$.
\Cref{app:proofs:rms} derives the first-order gain of $\Delta\theta_n^{(0)}$.

\subsection{Calibrating and Limiting Velocity Changes}
\label{sec:method:es}
\label{sec:method:diloco}

\noindent\textbf{Calibrating each tensor once.}
Equal changes in coefficient space can have unequal effects on the flow.
At a fixed state, let $\bm J_{\vv,\iota}$ be the velocity Jacobian with respect to tensor $\iota$.
For a probe with $\E[\vepsilon\vepsilon^\top]=\rmI$, the expected squared change in the linearized velocity is
\begin{equation}
\label{eq:velocity_energy}
 \E_{\vepsilon}\|\sigma_n S_\iota\bm J_{\vv,\iota}\vepsilon\|_2^2
 = \sigma_n^2 S_\iota^2\|\bm J_{\vv,\iota}\|_F^2 .
\end{equation}
We scale probes by inverse sensitivity~\citep{lehman2018safe}, measured here on flow velocity.
At initialization we perturb each tensor alone with two random unit-RMS probes of radius $\sigma_{{\rm cal},\iota}$.
We average the relative squared velocity change over probes and cached states to obtain $\bar{\mathcal D}_\iota$, using the normalization in \cref{eq:drift_gate}.
We then fix
\begin{equation}
\label{eq:vel_calib}
 \hat{\nu}_\iota=\frac{\sqrt{\bar{\mathcal D}_\iota}}{\sigma_{{\rm cal},\iota}},\qquad
 S_\iota=\frac{1}{\max(\hat{\nu}_\iota,10^{-6})} .
\end{equation}
Sensitive tensors receive smaller perturbations and updates. Calibration balances their local effects on velocity. The effect on reward also depends on the direction of each change (\cref{app:proofs:flow_structure}).

\noindent\textbf{Checking each local step.}
Calibration treats tensors in isolation. To check their joint effect, we cache the latent, time and prompt $\bm\psi_b=(\vx_b,t_b,\vc_b)$ along with the velocity predicted at the current center.
For the proposed step $\Delta\theta_n$ and a trial multiplier $\eta$, we compute
\begin{equation}
\label{eq:drift_gate}
 \mathcal{D}_b(\eta)=\frac{\RMS^2\!\left(\vv_{\theta_n+\eta\Delta\theta_n}(\bm\psi_b)-\vv_{\theta_n}(\bm\psi_b)\right)}{\max\!\left(\RMS^2(\vv_{\theta_n}(\bm\psi_b)),10^{-8}\right)} .
\end{equation}
We accept a step only if the mean and maximum drift over cached states do not exceed their respective budgets.
We may enlarge a conservative first trial and halve the length after a violation. If all trials fail, the center stays fixed.
A separate penalty measures deviation from the initial generator at the end of each rollout (\cref{app:ledger:penalty}).

\noindent\textbf{Synchronizing workers.}
Each of $N_{\rm w}$ workers runs $N_{\mathrm{sync}}$ local updates from $\theta_{\mathrm{sync}}$ with its own seed, as in DiLoCo~\citep{douillard2023diloco}.
Let~$\bar\Delta$ be their mean displacement from $\theta_{\mathrm{sync}}$.
We evaluate $\theta_{\mathrm{sync}}+\alpha\bar\Delta$ for $\alpha\in\mathcal A$ on a fresh batch of $P_{\mathrm{ls}}$ training prompts.
Relative to $\alpha=0$, let $\bar d_\alpha$ and $s_{\rm gain}(\alpha)$ denote the mean and standard deviation of the per-prompt gains in the unweighted reward sum (\emph{Combined}, \cref{sec:experiments:setup}).
With reference penalty $\mathcal P_\alpha$, the line search maximizes
\begin{equation}
\label{eq:lcb_ls}
 L(\alpha)=\bar d_\alpha-\lambda_{\mathrm{SE}}\frac{s_{\rm gain}(\alpha)}{\sqrt{P_{\mathrm{ls}}}}-(\mathcal P_\alpha-\mathcal P_0)
\end{equation}
subject to a maximum drop $\tau_{\mathrm{clip}}$ in mean CLIP/100.
The standard error penalty favors consistent gains. We set $\lambda_{\mathrm{SE}}$ to $0.5$ for four-step training and $0.25$ for multi-step training. The feasible choice $\alpha=0$ gives $L(0)=0$ and retains the old center (\cref{alg:forwardrl}).

\begin{algorithm}[htbp]
\caption{One synchronization window of \ours{}}
\label{alg:forwardrl}
\small
\begin{algorithmic}[1]
\STATE \textbf{Input} Center $\theta_{\mathrm{sync}}$, frozen singular vectors and values, scales $\bm S$, worker count $N_{\rm w}$, grid $\mathcal A$.
\STATE \textbf{On each worker in parallel} set $\theta_0=\theta_{\mathrm{sync}}$.
\FOR{$n=0$ to $N_{\mathrm{sync}}-1$}
  \STATE Activate the next group of adapters.\hfill\mbox{Eq.~\eqref{eq:spectral_update}}
  \STATE Draw $K$ probes and $P$ prompt-noise pairs.
  \STATE Generate and score $2KP$ images.\hfill\mbox{Eq.~\eqref{eq:antithetic_candidates}}
  \STATE Use $\vomega$ to propose a step and apply momentum.\hfill\mbox{Eq.~\eqref{eq:flowdice_update}}
  \STATE Set $\theta_{n+1}$ by the drift check.\hfill\mbox{Eq.~\eqref{eq:drift_gate}}
\ENDFOR
\STATE Average the $N_{\rm w}$ worker displacements to obtain $\bar\Delta$.
\STATE Select the best feasible $\alpha^\star\in\mathcal A$.\hfill\mbox{Eq.~\eqref{eq:lcb_ls}}
\STATE \textbf{Return} $\theta_{\mathrm{sync}}+\alpha^\star\bar\Delta$.
\end{algorithmic}
\end{algorithm}

\section{Experiments}
\label{sec:experiments}

\input{fig/Compute_and_flux3}
\begin{table*}[tp]
\centering
\caption{\textbf{DrawBench results on SD3.5-Medium and FLUX.3.}
We use 800 images each in (a) and (b) and 200 in (c).
We report CLIP logits divided by 100. Combined sums HPSv2.1, PickScore/26 and this value.
\textbf{Bold} and \underline{underline} mark first and second place per panel.}
\label{tab:main_fewstep}
\small
\setlength{\tabcolsep}{3.6pt}
\renewcommand{\arraystretch}{1.06}
\resizebox{\textwidth}{!}{%
\begin{tabular}{@{}llrrrrrrrrr@{}}
\toprule
& & \multicolumn{3}{c}{\textbf{Training Rewards (a, b)}} & \multicolumn{1}{c}{\textbf{Aggregate}} & \multicolumn{1}{c}{\textbf{Reward (c)}} & \multicolumn{4}{c}{\textbf{Held Out in All Panels}} \\
\cmidrule(lr){3-5}\cmidrule(lr){6-6}\cmidrule(lr){7-7}\cmidrule(l){8-11}
\textbf{Method} & \textbf{Compute} & \textbf{HPSv2.1}$\uparrow$ & \textbf{PickScore}$\uparrow$ & \textbf{CLIP}$\uparrow$ & \textbf{Combined}$\uparrow$ & \textbf{HPSv3++}$\uparrow$ & \textbf{DeQA}$\uparrow$ & \textbf{UR2}$\uparrow$ & \textbf{ImgR}$\uparrow$ & \textbf{Aes.}$\uparrow$ \\
\midrule
\multicolumn{11}{@{}l}{\tblband{(a) Base SD3.5-Medium, 40-step Euler evaluation}}\\
\midrule
Base SD3.5-Medium & 0\,h & 0.2794 & 22.3768 & 0.2845 & 1.4245 & 7.156 & 4.055 & 3.208 & 0.859 & 5.367 \\
FlowGRPO Fast~\citep{liu2025flow} & 100.8\,h & \second{0.3373} & 23.4864 & \second{0.2851} & 1.5257 & 9.711 & 3.946 & 3.438 & \second{1.407} & \best{6.100} \\
GRPO-Guard~\citep{wang2025grpoguard} & 98.6\,h & 0.3350 & \second{23.5461} & 0.2846 & 1.5252 & 10.936 & \second{4.169} & \best{3.587} & 1.397 & 6.008 \\
DiffusionNFT~\citep{zheng2025diffusionnft} & 100.9\,h & 0.3372 & \best{23.5658} & 0.2837 & \second{1.5273} & \best{11.327} & 4.162 & 3.465 & \best{1.440} & \second{6.021} \\
\midrule
\rowcolor{flowBlue}
\ours{} & 101.0\,h & \best{0.3392} & 23.3422 & \best{0.2937} & \best{1.5306} & \second{10.967} & \best{4.220} & \second{3.486} & 1.351 & 5.948 \\
\midrule
\multicolumn{11}{@{}l}{\tblband{(b) Four-step distilled SD3.5-Medium}}\\
\midrule
AC-DMD cold start & 0\,h & 0.2949 & 22.5115 & \second{0.2824} & 1.4431 & 9.106 & 4.158 & 3.289 & 0.992 & 5.495 \\
AnyFlow cold start & 0\,h & 0.2972 & 22.4130 & \best{0.2880} & 1.4472 & 8.681 & 4.073 & 3.352 & 1.150 & 5.349 \\
\midrule
$R_{\rm dm}$~\citep{fan2026rdm} & 173.5\,h & 0.3126 & 22.6634 & 0.2818 & 1.4660 & 9.946 & 4.153 & 3.421 & 1.174 & 5.561 \\
RTDMD~\citep{huang2026rtdmd} & 224\,h & \second{0.3327} & 23.2619 & 0.2760 & 1.5034 & 10.769 & \second{4.264} & 3.375 & \second{1.302} & \second{6.087} \\
MeanFlowNFT~\citep{huang2026meanflownft} & 150.3\,h & 0.3281 & \second{23.2821} & 0.2818 & \second{1.5054} & \second{10.968} & 4.237 & \second{3.425} & \best{1.374} & 6.033 \\
\midrule
\rowcolor{flowBlue}
\ours{} & 98.7\,h & \best{0.3338} & \best{23.3238} & 0.2766 & \best{1.5074} & \best{11.108} & \best{4.269} & \best{3.434} & 1.301 & \best{6.194} \\
\midrule
\multicolumn{11}{@{}l}{\tblband{(c) Base FLUX.3 (5.6B), 20-step Euler evaluation (HPSv3++ only)}}\\
\midrule
Base FLUX.3 (5.6B) & 0\,h & \second{0.2716} & \second{22.3143} & \best{0.2859} & \second{1.4158} & \second{3.344} & \second{4.229} & \second{3.272} & \second{0.730} & \second{5.356} \\
\rowcolor{flowBlue}
\ours{} & 179.8\,h & \best{0.3127} & \best{22.3423} & \second{0.2634} & \best{1.4354} & \best{9.817} & \best{4.383} & \best{3.575} & \best{0.904} & \best{5.831} \\
\bottomrule
\end{tabular}}
\end{table*}

\newcommand{\fourstepgrid}[2]{%
  \begingroup
  \footnotesize\color{rdInk}
  \setlength{\tabcolsep}{0pt}
  \begin{tabular*}{\linewidth}{@{\extracolsep{\fill}}r@{\hspace{5pt}}cccccc@{}}
    & #1\\[3pt]
    #2
  \end{tabular*}%
  \endgroup}

\begin{figure*}[tp]
\centering
\fourstepgrid{%
  \shortstack{An elephant\\under the sea} &
  \shortstack{A zebra to the right\\of a fire hydrant} &
  \shortstack{A train on\\a surfboard} &
  \shortstack{A mouse under\\a mushroom} &
  \shortstack{A sheep to the right\\of a wine glass} &
  \shortstack{``Hello World''\\in fireworks}%
}{%
  AC-DMD
    & \raisebox{-.5\height}{\includegraphics[width=.147\linewidth]{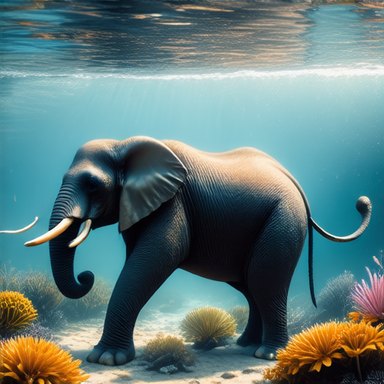}}
    & \raisebox{-.5\height}{\includegraphics[width=.147\linewidth]{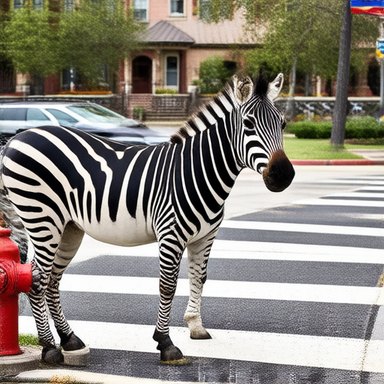}}
    & \raisebox{-.5\height}{\includegraphics[width=.147\linewidth]{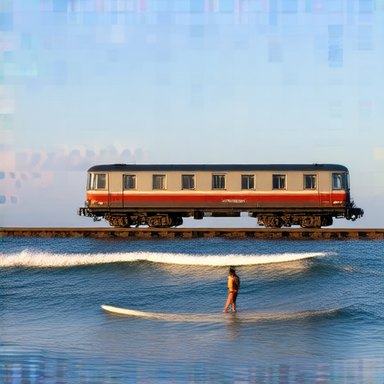}}
    & \raisebox{-.5\height}{\includegraphics[width=.147\linewidth]{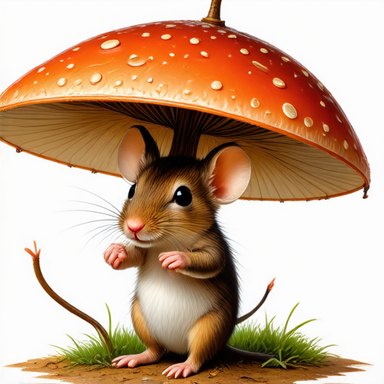}}
    & \raisebox{-.5\height}{\includegraphics[width=.147\linewidth]{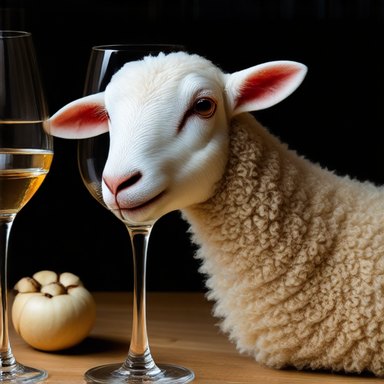}}
    & \raisebox{-.5\height}{\includegraphics[width=.147\linewidth]{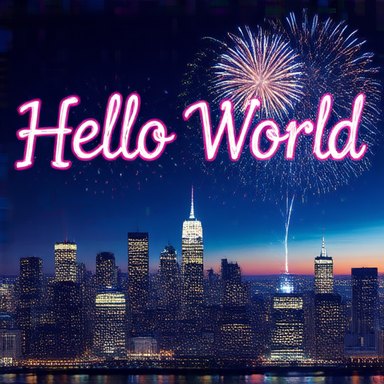}}\\\noalign{\vskip 2pt}
  RTDMD
    & \raisebox{-.5\height}{\includegraphics[width=.147\linewidth]{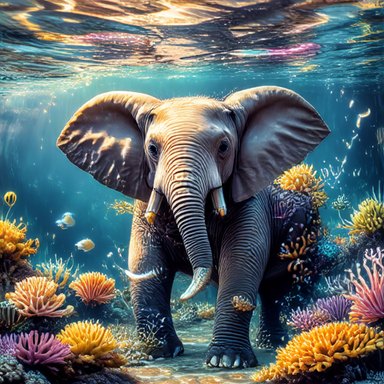}}
    & \raisebox{-.5\height}{\includegraphics[width=.147\linewidth]{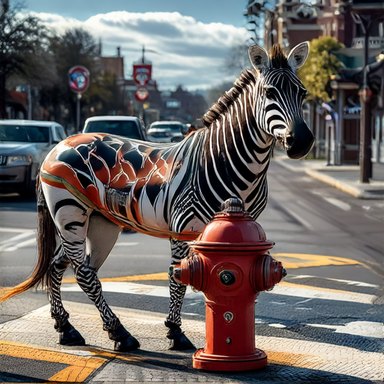}}
    & \raisebox{-.5\height}{\includegraphics[width=.147\linewidth]{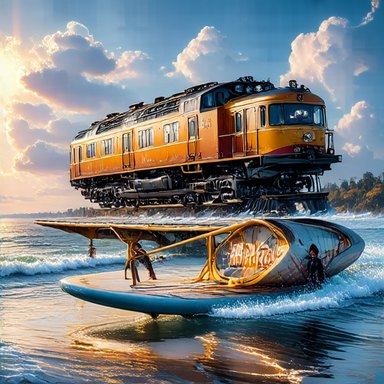}}
    & \raisebox{-.5\height}{\includegraphics[width=.147\linewidth]{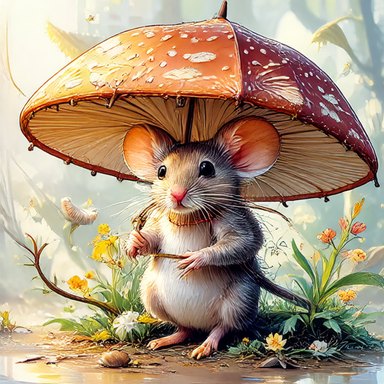}}
    & \raisebox{-.5\height}{\includegraphics[width=.147\linewidth]{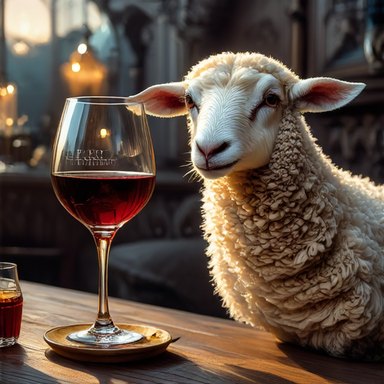}}
    & \raisebox{-.5\height}{\includegraphics[width=.147\linewidth]{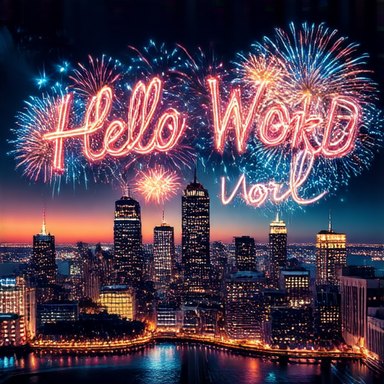}}\\\noalign{\vskip 2pt}
  \textcolor{rdTeal}{\textbf{\ours{}}}
    & \raisebox{-.5\height}{\includegraphics[width=.147\linewidth]{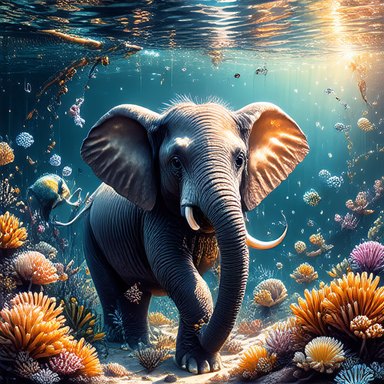}}
    & \raisebox{-.5\height}{\includegraphics[width=.147\linewidth]{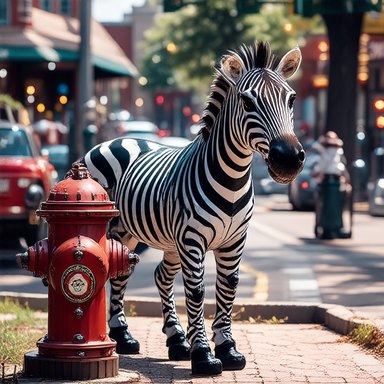}}
    & \raisebox{-.5\height}{\includegraphics[width=.147\linewidth]{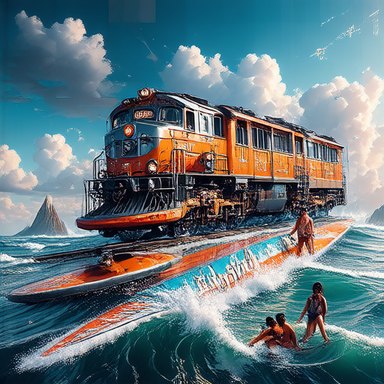}}
    & \raisebox{-.5\height}{\includegraphics[width=.147\linewidth]{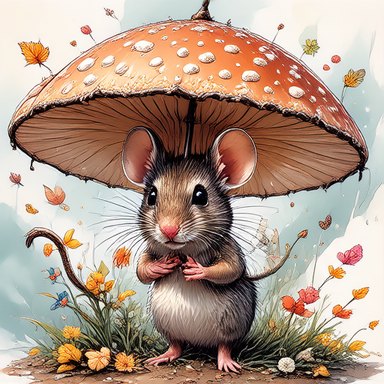}}
    & \raisebox{-.5\height}{\includegraphics[width=.147\linewidth]{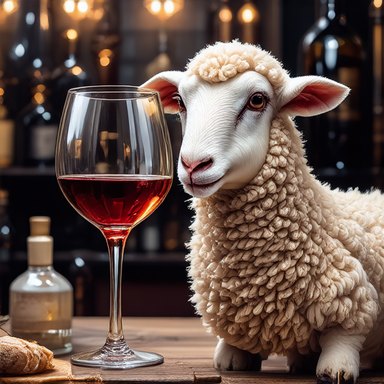}}
    & \raisebox{-.5\height}{\includegraphics[width=.147\linewidth]{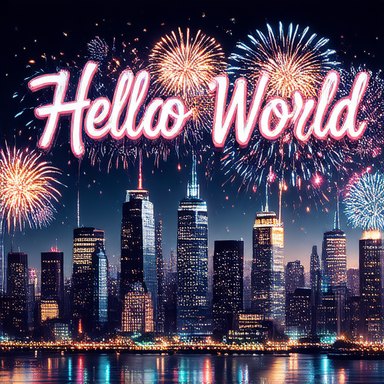}}%
}
\caption{\textbf{Four-step SD3.5-Medium on DrawBench.}
We fix seed 42 and use each method's sampler and checkpoint from \cref{tab:main_fewstep}b.}
\label{fig:four_step_examples}
\end{figure*}

\subsection{Experimental Setup}
\label{sec:experiments:setup}

\noindent\textbf{Models and sampling.}
We initialize distilled SD3.5-Medium from AC-DMD~\citep{huang2026rtdmd} and use four Euler steps at guidance scale 1.
For base SD3.5-Medium, we train with 12--16 steps and evaluate with 40 Euler steps at guidance 4.5.
Base FLUX.3 (5.6B)~\citep{bfl2026flux3image} uses 20 Euler steps at guidance~4.

\noindent\textbf{Rewards and evaluation.}
We train SD3.5-Medium on Pick-a-Pic prompts after removing exact matches to DrawBench~\citep{saharia2022photorealistic}.
We evaluate HPSv2.1~\citep{wu2023human}, PickScore~\citep{kirstain2023pickapic} and CLIP ViT-L/14~\citep{radford2021learning} on 800 DrawBench images (200 prompts $\times$ 4 seeds at $512\times512$).
We aggregate these training rewards as
\[
  \text{Combined}=\text{HPSv2.1}+\text{PickScore}/26+\text{CLIP}/100.
\]
For SD3.5-Medium, we hold out DeQA-Score-Mix3~\citep{you2025deqa}, HPSv3++~\citep{liu2026hpsv3scalingrewardmodels}, UnifiedReward-2.0 (UR2)~\citep{unifiedreward}, ImageReward~\citep{xu2023imagereward} and LAION Aesthetic~\citep{schuhmann2022aesthetic} from training and line search.
On FLUX.3, we optimize HPSv3++ alone and use the other eight metrics, including Combined, only for evaluation. We report all nine scores on 200 DrawBench images.

\noindent\textbf{Baselines and budgets.}
\Cref{tab:main_fewstep} reports training costs in H200 GPU-hours, excluding evaluation.
RTDMD combines CPS sampling~\citep{wang2025cps} with SubGRPO and distribution matching~\citep{huang2026rtdmd}.
MeanFlowNFT starts from AnyFlow Stage 1+2~\citep{gu2026anyflow,huang2026meanflownft}.
\Cref{app:proofs:voting} details our search settings.

\subsection{Main Results}
\label{sec:experiments:main}
\label{sec:experiments:multistep}
\label{sec:experiments:flux3}

\noindent\textbf{Few-step SD3.5-Medium.}
\ours{} raises Combined from 1.4431 to 1.5074 in 98.7 GPU-hours and leads on seven of nine metrics (\cref{tab:main_fewstep}b).
The closest method on Combined is MeanFlowNFT (1.5054 in 150.3 GPU-hours), which scores higher on ImageReward and CLIP.
RTDMD reaches 1.5034 in 224 GPU-hours (\cref{fig:compute_and_flux3}a--b).
\ours{} uses 44\% of RTDMD's GPU-hours while scoring about $5.5\times$ as many rollout images (6.30M vs.\ 1.15M).
Continuing the same spectral run to 148.3 GPU-hours adds 0.0022 to Combined (\cref{tab:ablation_design}a).
\Cref{fig:four_step_examples,fig:app_four_step} show matched samples.

\noindent\textbf{Multi-step SD3.5-Medium.}
\ours{} achieves the highest Combined score (1.5306) in 101 GPU-hours, followed by DiffusionNFT (1.5273) and FlowGRPO Fast (1.5257) (\cref{tab:main_fewstep}a).
\ours{} also leads on HPSv2.1, CLIP and DeQA. Relative to DiffusionNFT, the largest contribution to the Combined gain comes from CLIP/100 ($+0.0100$), which offsets the drop in PickScore/26 ($-0.0086$).
DiffusionNFT leads on PickScore, HPSv3++ and ImageReward.
\Cref{app:ledger:qualitative} compares their outputs on the same DrawBench prompts.

\noindent\textbf{Transfer to FLUX.3.}
On base FLUX.3, \ours{} raises HPSv3++ from 3.344 to 9.817 in 179.8 GPU-hours (\cref{tab:main_fewstep}c).
Seven of the eight held-out metrics improve, including Combined, which rises from 1.4158 to 1.4354.
Optimizing HPSv3++ alone raises HPSv2.1 by 0.0411 and PickScore/26 by 0.0011.
A drop of 0.0225 in CLIP/100 offsets just over half of their joint gain.
\Cref{fig:app_flux3} shows samples from an earlier checkpoint at 22.4 GPU-hours.
On 16-step distilled FLUX.3, output-only search raises HPSv3++ from 5.052 to 9.204 in 11.6 GPU-hours.

\noindent\textbf{Peak GPU memory.}
With one image per GPU, \ours{} and checkpointed LoRA use similar amounts of memory for the SD3.5-Medium DiT~\citep{peebles2023dit,esser2024scaling} (\cref{fig:compute_and_flux3}c).
The gap widens as the micro-batch grows.
At 32 images per GPU, peak memory reaches 6.80\,GiB for \ours{}, 11.95\,GiB for checkpointed LoRA and 21.59\,GiB for RTDMD's three DiTs.
Direct backpropagation through four sampling steps already requires 83.1\,GiB at 16 images per GPU.
The paired comparison uses scores from the end of each rollout.
After each forward pass, \ours{} can release the intermediate DiT activations that backpropagation would require and reuse their memory at the next sampling step.

\filbreak
\subsection{Ablations}
\label{sec:experiments:bias}

\begin{table*}[tp]
\centering
\caption{\textbf{Four-step SD3.5-Medium ablations on DrawBench.}
All panels use AC-DMD (\cref{tab:main_fewstep}b) as the reference. $\Delta$ is the gain in Combined over 1.4431.
We report CLIP logits divided by 100. In (c), Calib.\ includes velocity calibration, drift gating and synchronized line search.
Rows C--F use about 150 GPU-hours each. B optimizes HPSv2.1 and PickScore only. Dashes in metric columns indicate missing scores.}
\label{tab:ablation_design}
\small

\begin{minipage}[t]{0.568\textwidth}
\vspace{0pt}
\centering
\setlength{\tabcolsep}{2.1pt}
\renewcommand{\arraystretch}{1.10}
\resizebox{\linewidth}{!}{%
\begin{tabular}{@{}lrrrrrr@{}}
\toprule
\multicolumn{7}{@{}l}{\textbf{(a) Search coordinates: LoRA vs.\ pretrained SVD}} \\
\midrule
\textbf{Parameterization} & \textbf{Budget} & \textbf{HPSv2.1}$\uparrow$ & \textbf{Pick.}$\uparrow$ & \textbf{CLIP}$\uparrow$ & \textbf{Comb.}$\uparrow$ & \dt{$\bm\Delta(\uparrow)$} \\
\midrule
LoRA-$A$ only ($\bm B{=}\mathbf{0}$ init.) & --- & \multicolumn{5}{c}{\textit{degenerate ($\Delta\bm W{=}\bm B\bm A{\equiv}\mathbf{0}$, 0 shift)}} \\
Low-rank PCA-LoRA (rank 4) & 10.0\,h & 0.3001 & 22.73 & 0.2752 & 1.4494 & \dt{+0.0063} \\
LoRA-$AB$ (rank 64, alternating) & 33.6\,h & 0.3206 & 22.66 & 0.2733 & 1.4656 & \dt{+0.0225} \\
LoRA-$AB$ (rank 4, learned $A,B$) & 33.6\,h & 0.3207 & 22.65 & 0.2726 & 1.4644 & \dt{+0.0213} \\
LoRA-$B$ (rank 4, random $A$) & 33.6\,h & 0.3267 & 22.61 & 0.2681 & 1.4643 & \dt{+0.0212} \\
LoRA-$B$ (rank 4, $A$ from BP) & 33.6\,h & \best{0.3373} & 22.67 & 0.2674 & 1.4767 & \dt{+0.0336} \\
\midrule
Pretrained SVD $\diag(\bm s)$ only & 10.0\,h & 0.3106 & 22.94 & 0.2770 & 1.4698 & \dt{+0.0267} \\
\rowcolor{flowBlue}
\ours{} ($\bm s,\bm M$, $\rmix{=}48$) & 10.0\,h & 0.3190 & 23.03 & 0.2755 & 1.4803 & \dt{+0.0372} \\
\rowcolor{flowBlue}
\ours{} ($\bm s,\bm M$, $\rmix{=}48$) & 29.1\,h & 0.3266 & \second{23.17} & \best{0.2775} & \second{1.4951} & \dtsec{+0.0520} \\
\rowcolor{flowBlue}
\ours{} ($\bm s,\bm M$, $\rmix{=}48$) & 148.3\,h & \second{0.3347} & \best{23.33} & \second{0.2774} & \best{1.5096} & \dtbest{+0.0665} \\
\bottomrule
\end{tabular}}
\end{minipage}%
\hfill
\begin{minipage}[t]{0.418\textwidth}
\vspace{0pt}
\centering
\setlength{\tabcolsep}{2.7pt}
\renewcommand{\arraystretch}{1.07}
\resizebox{\linewidth}{!}{%
\begin{tabular}{@{}lrrrr@{}}
\toprule
\multicolumn{5}{@{}l}{\textbf{(b1) Update rule (480 updates, 2 seeds)}} \\
\midrule
\textbf{Update Rule} & \textbf{HPSv2.1}$\uparrow$ & \textbf{Pick.}$\uparrow$ & \textbf{Comb.}$\uparrow$ & \textbf{HPSv3++}$\uparrow$ \\
\midrule
AC-DMD reference & 0.2949 & 22.51 & 1.4431 & 9.11 \\
Raw SGD ($O_1$) & \best{0.3166} & 22.53 & 1.4537 & 8.54 \\
Momentum ($O_2$, $\beta{=}0.5$) & 0.3157 & 22.45 & 1.4493 & 8.33 \\
Adam ($O_3$, $2\times$ state) & 0.3156 & \second{22.63} & \second{1.4615} & \second{9.61} \\
\rowcolor{flowBlue}
Normalized $\vq$-RMS ($O_0$, \ours{}) & \second{0.3163} & \best{22.65} & \best{1.4617} & \best{9.63} \\
\bottomrule
\end{tabular}}

\vspace{4pt}

\resizebox{\linewidth}{!}{%
\begin{tabular}{@{}lrrrr@{}}
\toprule
\multicolumn{5}{@{}l}{\textbf{(b2) Velocity calibration (10.0\,GPU-h)}} \\
\midrule
\textbf{Scale Choice} & \textbf{Pick.}$\uparrow$ & \textbf{CLIP}$\uparrow$ & \textbf{Comb.}$\uparrow$ & \dt{$\bm\Delta(\uparrow)$} \\
\midrule
AC-DMD reference & 22.51 & \best{0.2824} & 1.4431 & \dt{---} \\
Constant median ($S_\iota{\equiv}2.04$) & 22.89 & 0.2674 & 1.4704 & \dt{+0.0273} \\
Uniform ($S_\iota{\equiv}1.0$) & \second{22.99} & 0.2699 & \second{1.4748} & \dtsec{+0.0317} \\
\rowcolor{flowBlue}
Calibrated (\cref{eq:vel_calib}, \ours{}) & \best{23.03} & \second{0.2755} & \best{1.4803} & \dtbest{+0.0372} \\
\bottomrule
\end{tabular}}
\end{minipage}

\vspace{3.5pt}

\setlength{\tabcolsep}{2.7pt}
\renewcommand{\arraystretch}{1.01}
\resizebox{\textwidth}{!}{%
\begin{tabular}{@{}llccccrrrrrrrrr@{}}
\toprule
& & \multicolumn{4}{c}{\textbf{Core Design}} & \multicolumn{4}{c}{\textbf{Training Rewards \& Aggregate}} & \multicolumn{5}{c}{\textbf{External Evaluators}} \\
\cmidrule(lr){3-6}\cmidrule(lr){7-10}\cmidrule(l){11-15}
\textbf{Cfg} & \textbf{Search Configuration} & \textbf{Calib.} & \textbf{SVD} & \textbf{Decay} & \textbf{Ref.} & \textbf{HPSv2.1}$\uparrow$ & \textbf{PickScore}$\uparrow$ & \textbf{CLIP}$\uparrow$ & \textbf{Combined}$\uparrow$ & \textbf{DeQA}$\uparrow$ & \textbf{HPSv3++}$\uparrow$ & \textbf{UR2}$\uparrow$ & \textbf{ImgR}$\uparrow$ & \textbf{Aes.}$\uparrow$ \\
\midrule
\multicolumn{15}{@{}l}{\tblband{(c) Training rewards and external scores across search configurations}}\\
\midrule
A & Pretrained AC-DMD cold start (0\,h) & --- & --- & --- & --- & 0.2949 & 22.512 & \second{0.2824} & 1.4431 & 4.158 & 9.106 & 3.289 & 0.992 & 5.495 \\
B & Naive LoRA-$AB$ ES (rank 64, 82\,h) & --- & --- & --- & --- & 0.3122 & 22.358 & 0.2502 & 1.4224 & --- & 5.830 & --- & 0.975 & \best{6.329} \\
C & Bias-only ES & $\checkmark$ & --- & --- & --- & \best{0.3391} & \second{23.328} & \best{0.2842} & \best{1.5206} & 3.511 & 8.208 & 3.260 & 1.191 & 6.149 \\
D & Pretrained SVD ($\rmix{=}32$) & $\checkmark$ & $\checkmark$ & --- & --- & 0.3300 & 23.194 & 0.2762 & 1.4982 & 4.138 & 10.012 & 3.333 & 1.259 & \second{6.187} \\
E & SVD with AdaLN (15 families) & $\checkmark$ & $\checkmark$ & $\checkmark$ & --- & \second{0.3350} & 23.210 & 0.2783 & 1.5060 & \second{4.185} & \second{10.543} & \second{3.338} & \second{1.305} & 6.130 \\
\rowcolor{flowBlue}
F & \ours{} ($\rmix{=}48$, 13 families) & $\checkmark$ & $\checkmark$ & $\checkmark$ & $\checkmark$ & 0.3347 & \best{23.334} & 0.2774 & \second{1.5096} & \best{4.263} & \best{11.051} & \best{3.425} & \best{1.309} & 6.182 \\
\bottomrule
\end{tabular}}
\end{table*}

\noindent\textbf{Search coordinates.}
At the same ES budget, changing the input basis yields a larger gain than increasing LoRA rank (\cref{tab:ablation_design}a).
Raising the rank from 4 to 64 adds 0.0012 to Combined when ES learns both factors.
At rank 4, replacing a fixed random input basis with one from early backpropagation raises Combined by 0.0124 on average, with gains on all five seeds (\cref{fig:prior_and_time}b).

What makes the early input basis useful? In a rank-32 LoRA run, the top four input directions learned in the first 20 steps still capture 65.8\% of the update energy at steps 101--120. The corresponding output directions capture only 10.5\% (\cref{fig:prior_and_time}a).
This asymmetry motivates fixing the input directions and adapting the output factor.
The diagnostic uses backpropagation to identify these directions. \ours{} takes its basis directly from the pretrained weights.

At 10 GPU-hours, mixing the top 48 modes raises the Combined gain from 0.0267 to 0.0372 (\cref{tab:ablation_design}a).
PCA-LoRA gains 0.0063 at the same budget, about a sixth as much.

In the controlled model, mixing expands the span from 720 to 2,070 distinct directions and increases the fraction of gradient energy retained from 9.28\% to 15.62\% (\cref{fig:subspace_analysis}g).
The lower energy per direction predicts weaker initial alignment at a fixed probe count (\cref{eq:ambient_squared}). The larger space nevertheless reaches a higher reward after 100 updates.

\noindent\textbf{Update scales.}
Stateless $\vq$-RMS matches Adam~\citep{kingma2015adam} within 0.0002 on Combined. Both improve HPSv3++, which drops with raw SGD or momentum (\cref{tab:ablation_design}b1).
Relative to unit scaling, velocity calibration raises Combined by 0.0055 and CLIP/100 by 0.0056 (\cref{tab:ablation_design}b2). DeQA falls from 4.277 to 4.196 and HPSv3++ from 10.142 to 9.745.

\filbreak
\noindent\textbf{Vote agreement.}
How sensitive is each update to the choice of prompts?
In one four-step run, we split each batch of 64 prompts in half and compare the two vote vectors before projection and momentum (\cref{tab:sd_vote_agreement}).
Their mean cosine is 0.1741 in the first synchronization window, 0.0099 in the middle and 0.0199 in the last.
This weak agreement motivates testing the average displacement of the three workers on 384 fresh prompts at each synchronization (\cref{tab:sd_search}).

\noindent\textbf{Reward overoptimization.}
Bias-only search (\cref{tab:ablation_design}c, row C) achieves the highest Combined score (1.5206), yet DeQA falls from 4.158 to 3.511 and HPSv3++ from 9.106 to 8.208.
At a similar budget of about 150 GPU-hours, spectral search (row D) scores lower on Combined (1.4982) but higher on all five held-out metrics. DeQA recovers to 4.138 and HPSv3++ reaches 10.012.
This reversal occurs before adding weight decay or the cold-reference guard. It suggests that susceptibility to reward overoptimization~\citep{gao2023overoptimization,hong2026hacking} may depend on the search space.
Both regularized spectral runs (rows E and F) exceed cold start on all five held-out metrics. The full method leads on four of the five.

\noindent\textbf{Layer contributions.}
At update 783 of four-step SD3.5-Medium, we remove one group of updates at a time and rescore 200 DrawBench prompts at seed 42.
Removing feed-forward updates lowers Combined by 0.0189, compared with at most 0.0059 for any other projection group.
Removing updates in blocks 0--11 or 12--23 lowers Combined by 0.0175 or 0.0232, respectively.

\newpage
\section{Conclusion}
\label{sec:conclusion}

\ours{} uses paired image scores to search pretrained singular subspaces with forward passes alone.
At initialization, the pretrained basis captures more reward gradient energy than matched random bases in both the controlled model and our four-pair CLIP diagnostic on distilled SD3.5-Medium.
In the controlled model, choosing a search space by initial gradient alignment alone would favor diagonal scaling. Mixing singular modes gives the search access to additional directions and achieves higher reward after 100 updates.
On SD3.5-Medium, \ours{} leads on aggregate reward at both four and 40 sampling steps.
On 5.6B-parameter FLUX.3, optimizing HPSv3++ alone improves seven of the eight held-out metrics.

\noindent\textbf{Limitations and Future Work.}
Each search direction requires two full rollouts per prompt.
With 32 directions and 64 prompts, each worker scores 4,096 images per local update before line search (\cref{tab:sd_search}).
In four-step training, \ours{} used 44\% of RTDMD's GPU-hours while scoring about $5.5\times$ as many images.
These savings may shrink as reward evaluation accounts for a larger share of the cost of each rollout.

Our results suggest that forward passes alone can suffice to align text-to-image flow models.
A natural question is how far this principle extends to other domains.

\noindent\textbf{Acknowledgments.}
We thank Jiaqi~Liao and Liangyu~Yuan for helpful discussions.

\clearpage
\linespread{1}\selectfont
\appendix
\setcounter{figure}{0}
\setcounter{table}{0}
\renewcommand{\thefigure}{S\arabic{figure}}
\renewcommand{\thetable}{S\arabic{table}}
\renewcommand{\theHfigure}{S\arabic{figure}}
\renewcommand{\theHtable}{S\arabic{table}}
\crefalias{section}{appendix}
\crefalias{subsection}{appendix}

\twocolumn[{%
\noindent{\large\bfseries Notation}\par
\smallskip
\small
\renewcommand{\arraystretch}{1.06}
\setlength{\tabcolsep}{4pt}
\begin{tabular*}{\textwidth}{@{\extracolsep{\fill}}llll@{}}
\toprule
\textbf{Symbol} & \textbf{Model and search space} & \textbf{Symbol} & \textbf{Probes and updates} \\
\midrule
$\vc,\vz$ & Prompt and sampling noise & $K,P$ & Counts of probes and prompt--noise pairs \\
$\nstep,j$ & Sampling step count and step index & $\vepsilon_k,\bm E$ & Probe $k$ and matrix of probe columns \\
$D,\dsub$ & Dimensions of weight space and subspace $\mathcal S$ & $\bm S,S_\iota$ & Calibration operator and scale for tensor $\iota$ \\
$\dparam,N_{\rm coef}$ & Active and total coefficient counts & $\sigma_n,\rho_n$ & Probe radius and target RMS step at update $n$ \\
$r,\rmix$ & Counts of retained and mixed modes & $\vomega,\vq_n$ & Projected votes and direction $\bm E\vomega$ \\
$\bm s,\bm M$ & Mode scales and mixing matrix & $\eta,\mathcal D_b$ & Trial multiplier and drift at cached state $b$ \\
$\Bspec,a_j$ & Spectral matrix and multiplier at call $j$ & $N_{\rm w},N_{\rm sync}$ & Workers and local updates per window \\
$\bm Q,\kappa^2$ & Orthonormal basis of $\mathcal S$ and gradient capture & $\vg,\mathbf C$ & Mean and covariance of example gradients \\
$\bm T,\bm\Gamma_{\bm T}$ & Weight perturbation map and output response & $\gcal,\bm b$ & Calibrated gradient and derivatives $\bm E^\top\gcal$ \\
\bottomrule
\end{tabular*}
\par\medskip
}]

\section{Gradient Capture in Spectral Search Spaces}
\label{app:proofs:prior}

A probe can change the output substantially and still have little effect on reward.
We separate these two effects to explain the capture ratios in \cref{fig:subspace_analysis}.

\subsection{Output Sensitivity and Reward Alignment}

Fix the prompts and noise. Let $\vy_{\rm end}(\bm w)$ stack the terminal states, $\bm H=\partial\vy_{\rm end}/\partial\bm w$ and $\vg_{\rm out}=\nabla_{\vy_{\rm end}}R$.
We perturb the adapted weights $\bm w$ by $\bm T\vepsilon$ for a fixed nonzero map $\bm T$ and $\E[\vepsilon\vepsilon^\top]=\rmI$.
By the chain rule, $\vg_{\rm amb}=\bm H^\top\vg_{\rm out}$. Normalizing the mean squared reward derivative by the mean squared weight change gives
\begin{align}
 \Phi_{\bm T}(\vg_{\rm out})
 &:= \frac{\E\langle\vg_{\rm amb},\bm T\vepsilon\rangle^2}
           {\E\|\bm T\vepsilon\|^2} \notag\\
 &= \frac{\|\bm T^\top\bm H^\top\vg_{\rm out}\|^2}{\|\bm T\|_F^2}
  = \vg_{\rm out}^\top\bm\Gamma_{\bm T}\vg_{\rm out}, \notag\\
 \bm\Gamma_{\bm T}&=\frac{(\bm H\bm T)(\bm H\bm T)^\top}{\|\bm T\|_F^2}.
 \label{eq:output_response}
\end{align}
For an orthonormal basis $\bm Q$ of dimension $\dsub$, this reduces to $\|\vg_{\rm amb}\|^2\kappa^2/\dsub$.
For equal dimensions, the response ratio is exactly the ratio of captured gradient energies.

We can estimate output sensitivity from two forward passes per probe.
For bounded probes and differentiable $\vy_{\rm end}$, the outputs $\vy_\pm=\vy_{\rm end}(\bm w\pm\sigma\bm T\vepsilon)$ satisfy
\[
 \lim_{\sigma\to0}\frac{\E\|\vy_+-\vy_-\|^2}{4\sigma^2\|\bm T\|_F^2}
 =\frac{\E\|\bm H\bm T\vepsilon\|^2}{\|\bm T\|_F^2}
 =\tr\bm\Gamma_{\bm T}.
\]
Only changes along $\vg_{\rm out}$ affect reward to first order.
For two maps with positive responses, let $\bm\Gamma_i=\bm\Gamma_{\bm T_i}$ and $\chi_i$ denote the fraction of output energy along $\vg_{\rm out}$. Then
\begin{align}
 \chi_i &= \frac{\vg_{\rm out}^\top\bm\Gamma_i\vg_{\rm out}}{\|\vg_{\rm out}\|^2\tr\bm\Gamma_i}, \notag\\[2pt]
 \frac{\Phi_{\bm T_1}(\vg_{\rm out})}{\Phi_{\bm T_0}(\vg_{\rm out})}
 &= \underbrace{\frac{\tr\bm\Gamma_1}{\tr\bm\Gamma_0}}_{\text{output sensitivity}}
    \ \times\ \underbrace{\frac{\chi_1}{\chi_0}}_{\text{reward alignment}} .
 \label{eq:sensitivity_split}
\end{align}

\subsection{From Spectral Coefficients to Weight Directions}

For one layer with gradient $\bm G$, the columns of $\bm U_r$ and $\bm V_r$ give the weight directions $\vu_i\vv_{i'}^\top$ in \cref{eq:spectral_update}.
For positive retained singular values, the $\dparam=r+\rmix^2$ coefficients span $\dsub=\dparam-\rmix$ directions. Both coefficients on each shared diagonal contribute to its variance.
Let $S_s,S_M$ be the tensor scales and $\sigma_i^W$ the singular values.
For \mbox{$1\le i,i'\le r$}, grouping identical directions in \cref{eq:output_response} gives
\[
\begin{aligned}
 w_{ii'} &= (\sigma_i^W)^2\bigl(S_s^2\,\mathbf 1_{\{i=i'\}}+S_M^2\,\mathbf 1_{\{i,i'\le\rmix\}}\bigr),\\[3pt]
 \Phi_{\bm T}(\vg_{\rm out})
 &= \frac{\sum_{i,i'} w_{ii'}\,(\vu_i^\top\bm G\vv_{i'})^2}{\sum_{i,i'}w_{ii'}} .
\end{aligned}
\]
Across layers we sum the numerators and denominators before dividing.
To isolate the span in \cref{fig:subspace_analysis}g, we give each distinct direction unit weight.

For the random reference, draw independent uniform left and right orthonormal frames.
Averaging over the left frame and then the right gives, for $\bm G\in\R^{n_{\rm out}\times n_{\rm in}}$,
\[
 \E(\vu_i^\top\bm G\vv_{i'})^2
 =\frac{\E\|\bm G\vv_{i'}\|^2}{n_{\rm out}}
 =\frac{\|\bm G\|_F^2}{n_{\rm out}n_{\rm in}} .
\]
The same expectation holds for the weighted average if the scales are fixed before drawing the frames.
StructZO studies a related projection onto activation directions in language models~\citep{yang2026structzo}.

\subsection{Gradient Capture in the Controlled Flow Model}
\label{app:ledger:response}

We compare the pretrained basis with one fixed random basis at initialization on the width-128 MMDiT (\cref{app:ledger:toy}).
Both adapters use $N_{\rm coef}=45(16+6^2)=2{,}340$ coefficients to span $\dsub=45(16+6^2-6)=2{,}070$ directions.
For 16 examples per class, we differentiate all 4,096 terminal coordinates through four sampler calls.
After removing singular value scales and duplicate diagonals, $(\bm H\bm Q)^\top\vg_{\rm out}$ agrees with direct differentiation of the adapter to relative error below $10^{-5}$.

\begin{table}[!ht]
\centering
\caption{\textbf{Two sources of gradient capture in the controlled flow model.}
The last three columns compare the pretrained basis with the same random draw. Ratios use unrounded values.}
\label{tab:response_split}
\footnotesize
\setlength{\tabcolsep}{2pt}
\renewcommand{\arraystretch}{1.15}
\begin{tabular*}{\linewidth}{@{\extracolsep{\fill}}lrrrrr@{}}
\toprule
& \multicolumn{2}{c}{Gradient capture} & \multicolumn{3}{c}{Pretrained / random} \\
\cmidrule(lr){2-3}\cmidrule(l){4-6}
Perturbation & Random & Pretrained & Sensitivity & Alignment & Capture \\
\midrule
Shared across calls & 0.223\% & 15.62\% & $17.29\times$ & $4.05\times$ & $\mathbf{69.99}\times$ \\
Scaled by $a_j$     & 0.221\% & 10.62\% & $24.22\times$ & $1.98\times$ & $\mathbf{48.05}\times$ \\
\bottomrule
\end{tabular*}
\end{table}

Scaling each call by $a_j$ increases the sensitivity advantage but roughly halves the alignment advantage, reducing the overall capture ratio (\cref{eq:sensitivity_split,tab:response_split}).

Mixing increases both capture and dimension. Let $\phi$ be the angle between the estimated update and the full gradient for a shared weight change. For $K$ uniform orthogonal probes with exact derivatives, \cref{eq:ambient_squared} gives
\[
 \frac{\E[\cos^2\phi_{\rm mix}]}{\E[\cos^2\phi_{\rm diag}]}
 =\frac{\kappa_{\rm mix}^2/\dsub^{\rm mix}}{\kappa_{\rm diag}^2/\dsub^{\rm diag}}
 =\frac{15.62\%\,/\,2{,}070}{9.28\%\,/\,720}
 \approx 0.59 .
\]
The energy per direction falls. \Cref{tab:toy_vote_signal} reports cosines for the scaled blockwise probes.

\subsection{Gradient Capture on Distilled SD3.5-Medium}
\label{app:ledger:sd_capture}

For \cref{fig:subspace_analysis}i, we pair eight training prompts in draw order (without replacement, Python seed 2026) and use noise seed 42 throughout.
At initialization we differentiate the mean CLIP ViT-L/14 logit divided by 100 through the decoder and four Euler steps at guidance 1.
We resize continuous $512\times512$ images bilinearly and apply CLIP normalization before any 8-bit rounding.
The initial weights and text embeddings use BF16, the rollout and gradients use FP32, and the projections use FP64.

Each of the 283 matrices shares its perturbation across calls. Its $\dparam=256+48^2=2{,}560$ coefficients span $\dsub=2{,}560-48=2{,}512$ distinct weight directions.
Let $\bm G_\ell$ be the gradient for matrix $\ell$ with $D_\ell$ entries and $\bm Q_\ell$ the basis of its subspace.
We pool energies over matrices for each prompt pair (\cref{tab:sd_capture_pairs}).
\[
\begin{aligned}
 \kappa_{\rm pre}^2
 &=\frac{\sum_\ell\|\bm Q_\ell^\top\operatorname{vec}(\bm G_\ell)\|^2}
        {\sum_\ell\|\bm G_\ell\|_F^2},\\
 \E\kappa_{\rm rand}^2
 &=\frac{\sum_\ell (\dsub/D_\ell)\|\bm G_\ell\|_F^2}
        {\sum_\ell\|\bm G_\ell\|_F^2}.
\end{aligned}
\]

\begin{table}[!ht]
\centering
\caption{\textbf{CLIP gradient capture at initialization.} The last row counts matrices above the random expectation. We compute the $7.1\times$ ratio from unrounded means.}
\label{tab:sd_capture_pairs}
\footnotesize
\setlength{\tabcolsep}{2pt}
\renewcommand{\arraystretch}{1.12}
\begin{tabular*}{\linewidth}{@{\extracolsep{\fill}}lrrrrr@{}}
\toprule
& Pair 1 & Pair 2 & Pair 3 & Pair 4 & Mean \\
\midrule
Pretrained basis & 0.453\% & 0.420\% & 0.665\% & 0.351\% & 0.472\% \\
Random expectation & 0.0681\% & 0.0687\% & 0.0675\% & 0.0629\% & 0.0668\% \\
Above expectation & 272 & 272 & 270 & 272 & 271.5 \\
\bottomrule
\end{tabular*}
\end{table}

\FloatBarrier
\section{Signal Quality of Forward-Only Updates}
\label{app:proofs}

\subsection{Probe Error and Prompt Sampling Error}
\label{app:proofs:zo}

For a locally linear reward, let $\bar{\vg}\in\R^{\dparam}$ be the mean gradient of the $P$ i.i.d.\ examples shared by all $K$ probes. We draw probes independently of the batch.
Then $\E\bar{\vg}=\vg$ and $\Cov(\bar{\vg})=\mathbf C/P$.
Conditional on $\bar{\vg}$, each central difference in \cref{eq:prelim_es} is $\langle\bar{\vg},\vepsilon_k\rangle$.
For either probe distribution below, $\E[\hat\vg\mid\bar{\vg}]=\bar{\vg}$. The vanishing cross term gives
\[
 \E\|\hat\vg-\vg\|^2
 =\underbrace{\E\|\hat\vg-\bar{\vg}\|^2}_{\text{probe error}}
 +\underbrace{\E\|\bar{\vg}-\vg\|^2}_{\text{batch error}} .
\]

\noindent\textbf{Gaussian probes.}
For one of $K$ independent standard Gaussian probes, set $\hat{\vg}_1=\langle\bar{\vg},\vepsilon\rangle\vepsilon$.
Rotating the first axis onto $\bar{\vg}$ for $\bar{\vg}\ne\mathbf 0$ gives
\[
\begin{aligned}
 \E[\|\hat{\vg}_1\|^2\mid\bar{\vg}]
 &=\|\bar{\vg}\|^2\Bigl(\E[\epsilon_1^4]+\sum_{i=2}^{\dparam}\E[\epsilon_1^2\epsilon_i^2]\Bigr)\\
 &=(\dparam+2)\|\bar{\vg}\|^2,\\
 \E[\|\hat\vg-\bar{\vg}\|^2\mid\bar{\vg}]
 &=\frac{1}{K}\bigl(\E[\|\hat{\vg}_1\|^2\mid\bar{\vg}]-\|\bar{\vg}\|^2\bigr)\\
 &=\frac{\dparam+1}{K}\|\bar{\vg}\|^2 .
\end{aligned}
\]
Averaging the last expression over batches with $\E\|\bar{\vg}\|^2=\|\vg\|^2+\tr(\mathbf C)/P$ gives \cref{eq:zo_mse}.

\noindent\textbf{Orthogonal probes.}
Let $\bm\Pi_K$ project onto the span of a uniform frame of $K\le\dparam$ probes of length $\sqrt{\dparam}$.
Substituting $\hat\vg=(\dparam/K)\bm\Pi_K\bar{\vg}$ and using $\bm\Pi_K^2=\bm\Pi_K$ and $\E\bm\Pi_K=(K/\dparam)\rmI_{\dparam}$ gives
\[
\begin{aligned}
 \E[\|\hat\vg\|^2\mid\bar{\vg}]
 &=\frac{\dparam^2}{K^2}\bar{\vg}^\top\E[\bm\Pi_K]\bar{\vg}=\frac{\dparam}{K}\|\bar{\vg}\|^2,\\
 \E[\|\hat\vg-\bar{\vg}\|^2\mid\bar{\vg}]
 &=\E[\|\hat\vg\|^2\mid\bar{\vg}]-\|\bar{\vg}\|^2\\
 &=\left(\frac{\dparam}{K}-1\right)\|\bar{\vg}\|^2 .
\end{aligned}
\]
At $K=\dparam$ the estimate recovers the batch gradient exactly. The remaining error is $\tr(\mathbf C)/P$.

\noindent\textbf{Alignment in weight space.}
When we probe the orthonormal basis $\bm Q$ in \cref{eq:main_ambient_factor} directly, each coefficient selects one basis vector, so $\dparam=\dsub$. The batch gradient $\bar{\vg}$ has mean $\vg_{\mathcal S}=\bm Q^\top\vg_{\rm amb}\ne\mathbf 0$ and covariance $\mathbf C_{\mathcal S}/P$.
Unbiasedness gives $\E\langle\bm Q\hat\vg,\vg_{\rm amb}\rangle=\|\vg_{\mathcal S}\|^2$.
The second moment then yields
\begin{equation}
\begin{aligned}
 &\frac{\E\langle\bm Q\hat\vg,\vg_{\rm amb}\rangle}
       {\sqrt{\E\|\bm Q\hat\vg\|^2}\,\|\vg_{\rm amb}\|}\\
 &=\frac{\|\vg_{\mathcal S}\|^2}
 {\sqrt{(\dsub/K)\bigl(\|\vg_{\mathcal S}\|^2+\tr(\mathbf C_{\mathcal S})/P\bigr)}\,\|\vg_{\rm amb}\|}\\[3pt]
 &=\underbrace{\sqrt{\frac{K}{\dsub}}\vphantom{\left(\frac{1}{P\|\vg_{\mathcal S}\|^2}\right)}}_{\text{probe coverage}}
 \ \underbrace{\kappa(\mathcal S)\vphantom{\left(\frac{1}{P\|\vg_{\mathcal S}\|^2}\right)}}_{\text{capture}}
 \ \underbrace{\left(1+\frac{\tr(\mathbf C_{\mathcal S})}{P\|\vg_{\mathcal S}\|^2}\right)^{-1/2}}_{\text{batch reliability}} .
\end{aligned}
 \label{eq:three_factor}
\end{equation}
This ratio of moments can differ from the expected cosine. It decreases as batch variance grows at fixed signal.

\subsection{Signal and Noise Across Batches}
\label{app:proofs:two_batches}

Fix the probe matrix $\bm E=[\vepsilon_1,\ldots,\vepsilon_K]\in\R^{\dparam\times K}$.
Let $\bm\delta_A,\bm\delta_B$ be the mean raw reward gaps on two independent batches drawn from the same distribution.
Conditional on $\bm E$, write $\bm\delta_i=\bm\mu+\bm\xi_i$ with zero-mean errors of covariance $\bm\Sigma_{\rm gap}$.
Expanding both products gives
\begin{equation}
\label{eq:vote_power}
\begin{aligned}
 &\E[\bm\delta_A^\top\bm\delta_B\mid\bm E]\\
 &\quad=\|\bm\mu\|^2+\E[\bm\xi_A^\top\bm\xi_B\mid\bm E]=\|\bm\mu\|^2,\\
 &\tfrac12\E[\|\bm\delta_A-\bm\delta_B\|^2\mid\bm E]\\
 &\quad=\tfrac12\E[\|\bm\xi_A\|^2+\|\bm\xi_B\|^2\mid\bm E]=\tr\bm\Sigma_{\rm gap} .
\end{aligned}
\end{equation}
The inner product and half the squared distance are unbiased for signal and noise power, respectively.
Their ratio can be biased. A single inner product can even be negative.

\subsection{First-Order Gain After Normalization}
\label{app:proofs:rms}

Let $\bm T$ map normalized coordinates to weight perturbations, including tensor calibration.
We absorb the call multipliers $a_j$ into the dependence of $J$ on $\bm w$.
Let $\gcal=\bm T^\top\nabla_{\bm w}J$ be the gradient in normalized coordinates. Its directional derivatives form $\bm b=\bm E^\top\gcal$.
With a linear reward and probe radius $\sigma$, the mean raw gaps are $\bm\mu=2\sigma\bm b$.

Averaging \cref{eq:vote_power} over probes gives
\[
\begin{aligned}
 \frac{\E[\bm\delta_A^\top\bm\delta_B]}{4\sigma^2 K}
 &=\frac{1}{K}\E\|\bm E^\top\gcal\|^2\\
 &=\frac{1}{K}\sum_{k=1}^K\gcal^\top\E[\vepsilon_k\vepsilon_k^\top]\gcal
  =\|\gcal\|^2 .
\end{aligned}
\]
This step uses only marginal isotropy. If $J$ averages rewards over a fixed set and we draw both batches independently with replacement from it, \cref{eq:output_response} gives $\|\gcal\|^2=\|\bm T\|_F^2\Phi_{\bm T}(\vg_{\rm out})$.

\noindent\textbf{From votes to a step.}
For the votes $\vomega$ in \cref{eq:flowdice_update}, $\vq_n=\bm E\vomega$.
A global frame satisfies $\bm E^\top\bm E=\dparam\rmI_K$. For stacked frames, tensor $\iota$ contributes $d_\iota\rmI_K$ and $\sum_\iota d_\iota=\dparam$, where $d_\iota$ counts its coefficients.
For $\vomega\ne\mathbf 0$ this gives
\[
 \RMS(\bm E\vomega)
 =\sqrt{\vomega^\top\bm E^\top\bm E\vomega/\dparam}
 =\|\vomega\|.
\]
Before momentum and acceptance tests, the weight proposal is $\delta\bm w=\rho_n\bm T\bm E\vomega/\|\vomega\|$.
For nonzero $\bm b$, its first-order gain is
\begin{align}
 \langle\nabla_{\bm w}J,\delta\bm w\rangle
 &=\rho_n\frac{\bm b^\top\vomega}{\|\vomega\|} \notag\\
 &=\rho_n\,\|\bm b\|\cos(\bm b,\vomega).
 \label{eq:rms_identity}
\end{align}
The signal power determines $\|\bm b\|$ at fixed radius. The angle determines how much of that signal the proposal uses.
Zero votes skip the step, and $\bm b=\mathbf 0$ gives zero first-order gain.

\subsection{From Velocity Changes to Paired Rewards}
\label{app:proofs:flow_structure}

Fix the prompt and noise in a deterministic Euler rollout. Assume the field and terminal reward, including decoding, are three times continuously differentiable.
At the center state $\bm\psi_j=(\vx_{t_j},t_j,\vc)$, write
\[
 \bm L_j=\rmI+\Delta t_j\,\partial_{\vx}\vv_{\theta_n}(\bm\psi_j),
 \qquad
 \bm J_j=\partial_\theta\vv_{\theta_n}(\bm\psi_j).
\]
For $\bm p_k=\bm S\vepsilon_k$, a dot denotes differentiation along $\theta_n+\zeta\bm p_k$ at $\zeta=0$. By \cref{eq:prelim_euler},
\begin{equation}
 \dot{\vx}_{t_{j+1}}=\bm L_j\dot{\vx}_{t_j}+\Delta t_j\,\bm J_j\bm p_k,
 \qquad \dot{\vx}_{t_0}=\mathbf 0 .
 \label{eq:terminal_jacobian}
\end{equation}
Set $\bm\lambda_{\nstep}=\nabla_{\vx_{t_{\nstep}}}R$ and $\bm\lambda_j=\bm L_j^\top\bm\lambda_{j+1}$.
Taking inner products in \cref{eq:terminal_jacobian} yields a telescoping sum,
\[
\begin{aligned}
 \Delta t_j\langle\bm\lambda_{j+1},\bm J_j\bm p_k\rangle
 &=\langle\bm\lambda_{j+1},\dot{\vx}_{t_{j+1}}\rangle-\langle\bm\lambda_j,\dot{\vx}_{t_j}\rangle,\\
 \dot R=\langle\bm\lambda_{\nstep},\dot{\vx}_{t_{\nstep}}\rangle
 &=\sum_{j=0}^{\nstep-1}\Delta t_j\langle\bm\lambda_{j+1},\bm J_j\bm p_k\rangle .
\end{aligned}
\]
Let $\delta\vv_{k,j}$ be half the difference of the two candidate velocities at the same center state $\bm\psi_j$.
Symmetry gives $\delta\vv_{k,j}=\sigma_n\bm J_j\bm p_k+O(\sigma_n^3)$.
Expanding the rewards along their respective trajectories yields
\begin{equation}
 \frac{R_k^+-R_k^-}{2}
 =\sum_{j=0}^{\nstep-1}\Delta t_j\langle\bm\lambda_{j+1},\delta\vv_{k,j}\rangle+O(\sigma_n^3).
 \label{eq:main_adjoint}
\end{equation}
Calibration rescales the local changes, but their contributions can cancel across calls.
The drift gate checks only cached states. Training uses measured rewards and requires no derivatives.

\section{Experimental Details and Diagnostics}
\label{app:proofs:voting}

\subsection{SD3.5-Medium Search Settings}
\label{app:ledger:settings}

\begin{table*}[tp]
\centering
\caption{\textbf{SD3.5-Medium search settings.} Each of $N_{\rm w}=3$ workers generates $2KP$ images per local update. The shared line search uses the evaluation sampler (\cref{sec:experiments:setup}). $N_{\rm tens}$ counts active tensors.}
\label{tab:sd_search}
\renewcommand{\arraystretch}{1.13}
\begin{tabular*}{.96\linewidth}{@{\extracolsep{\fill}}lrr@{\hspace{2em}}lr@{}}
\toprule
Setting & Four-step & Multi-step & Four-step parameter & Initial value \\
\midrule
Mixed modes $\rmix$ & 48 & 24 & Calibration radius $\sigma_{{\rm cal},\iota}$ & $0.05$ \\
Probe pairs $K$ & 32 & 24 & Probe radius $\sigma_n$ & $0.080\sqrt{2/N_{\rm tens}}$ \\
Prompts $P$ & 64 & 24 & RMS step $\rho_n$ & $0.018\sqrt{2/N_{\rm tens}}$ \\
Images $2KP$ & 4,096 & 1,152 & Mean drift limit $\tau_{\rm mean}$ & $0.004$ \\
Local updates $N_{\rm sync}$ & 27 & 48 & Maximum drift limit $\tau_{\max}$ & $0.016$ \\
Line search prompts $P_{\rm ls}$ & 384 & 256 & CLIP/100 tolerance $\tau_{\rm clip}$ & $0.0015$ \\
\bottomrule
\end{tabular*}
\end{table*}

\noindent\textbf{Four-step adapter.}
Each worker uses eight H200 GPUs. A cycle covers eight groups of three consecutive transformer blocks and one context input update.
The 283 projections span 13 families across image and text attention, feed-forward layers and the context input. Each matrix has $\dparam=2{,}560$ coefficients (\cref{app:ledger:sd_capture}).
At Euler interval midpoint $t$, \cref{eq:spectral_update} uses
\[
\begin{aligned}
 a_j&=\tfrac12(1-\cos(\pi u)),\\
 u&=\min\{1,\max\{0,(t-0.15)/0.40\}\}.
\end{aligned}
\]
For the schedule $(1,0.9,0.75,0.5,0)$, the four multipliers are $(1,1,1,0.1464)$.

\noindent\textbf{Four-step updates.}
At each synchronization we apply cosine decay to $\sigma_n$, $\rho_n$ and both drift limits, reaching $35\%$ of their initial values after 149 GPU-hours (\cref{tab:sd_search}).
A negative split-half cosine sets the trial step to $35\%$ of its scheduled length. Otherwise we may increase it by $35\%$.
We allow up to seven trials, halving the step after each drift violation. We apply decay $0.0025$ to accepted coefficients and use $\mathcal A=\{0,0.35,0.65,1,1.35\}$ for line search.

\subsection{Reward Weighting and Local Fitness}
\label{app:ledger:penalty}

\noindent\textbf{Scorer reliability.}
We standardize each scorer within each prompt over $2K$ candidates (standard deviation floor $0.002$).
Let $\tilde{\bm\delta}_A,\tilde{\bm\delta}_B$ be the mean standardized gaps on equal batch halves.
Under the independent noise model in \cref{eq:vote_power}, let $U$ denote mean signal power and $N$ the noise power of the full batch. Each half has noise power $2N$, so
\[
 \bar\gamma=\frac{\E\langle\tilde{\bm\delta}_A,\tilde{\bm\delta}_B\rangle}{\sqrt{\E\|\tilde{\bm\delta}_A\|^2\,\E\|\tilde{\bm\delta}_B\|^2}}
 =\frac{U}{U+2N},
 \quad
 \frac{U}{U+N}=\frac{2\bar\gamma}{1+\bar\gamma}.
\]
We approximate $\bar\gamma$ by the previous moving average of cosines (decay $0.90$), clipped below at zero.
We divide the signal fractions by their maximum and floor each at $0.35$, using the floor if all vanish.
These factors multiply $(1,1.30,1.25)$ for HPSv2.1, PickScore/26 and CLIP/100.

\noindent\textbf{Reference penalties.}
For matched prompts and noise, let $m_{\rm lat}$ be the mean squared difference between the candidate and initial terminal latents. With $[x]_+=\max(x,0)$, we use
\[
\begin{aligned}
 &\mathcal P_{\rm four}(m_{\rm lat},h)=0.15[m_{\rm lat}-0.80]_+^2\\
 &\quad+4\left([\log(0.975/h)]_+^2+[\log(h/1.07)]_+^2\right),\\
 &\mathcal P_{\rm multi}(m_{\rm lat},r_{\rm TV})=0.12[m_{\rm lat}-0.95]_+^2\\
 &\quad+\beta_{\rm TV}[\log(r_{\rm TV}/\tau_{\rm TV})]_+^2 .
\end{aligned}
\]
After subtracting a $3\times3$ local mean from each latent, we average the per-image ratios of residual standard deviations (candidate over initial) to obtain $h$.
On decoded RGB images, total variation (TV) is the sum of the mean absolute horizontal and vertical differences between adjacent pixels.
We use $r_{\rm TV}=\overline{\mathrm{TV}}_{\mathrm{cand}}/\overline{\mathrm{TV}}_{\mathrm{init}}$, where bars denote batch means. We floor $h$ and $r_{\rm TV}$ at $10^{-4}$.
The 12- and 16-step local rollouts use $(\beta_{\mathrm{TV}},\tau_{\mathrm{TV}})=(0.35,2.55)$ and $(0.35,2.35)$, respectively. The 40-step line search uses $(0.90,2.15)$.

For local fitness, we center penalties across candidates and divide by the mean within-prompt standard deviation of weighted scores.
This divisor and the within-prompt scale have a floor of $0.01$.
\Cref{eq:lcb_ls} uses raw penalties.

\subsection{Vote Projection and Agreement}
\label{app:ledger:vote_signal}

\noindent\textbf{CLIP projection.}
Let $\vomega_{\rm raw}$ contain fitness gaps scaled by $\sigma_n/(2K)$ and $\bm\delta_{\rm clip}$ the mean CLIP gaps.
If $\vomega_{\rm raw}^\top\bm\delta_{\rm clip}<0$, the gradient surgery projection~\citep{yu2020pcgrad} gives the nearest vote vector with nonnegative agreement,
\[
 \vomega=\vomega_{\rm raw}-\frac{\vomega_{\rm raw}^\top\bm\delta_{\rm clip}}{\|\bm\delta_{\rm clip}\|^2}\bm\delta_{\rm clip} .
\]
Otherwise $\vomega=\vomega_{\rm raw}$. Since $\bm E^\top\bm E=\dparam\rmI_K$, the change is also minimal in normalized coordinates.
Momentum and curvature can still reduce CLIP.
We skip directions with RMS at most $10^{-12}$ after projection.
Momentum weights the previous buffer by $0.35$ and the current unit-RMS direction by $0.65$. Both RMS calculations use all active coefficients.

\usetikzlibrary{plotmarks}
\begin{figure*}[tp]
\centering
\resizebox{\linewidth}{!}{%
\begin{tikzpicture}[
  x=42pt, font=\footnotesize, every node/.style={inner sep=0pt},
  grid line/.style={draw=black!20, line width=.28pt},
  frame/.style={draw=black, line width=.48pt},
  reference/.style={black, line width=.55pt, dash pattern=on 2.6pt off 1.8pt},
  input series/.style={paperblue, line width=.8pt, mark=diamond*, mark size=1.9pt},
  comparison/.style={paperorange, line width=.8pt, mark=*, mark size=1.4pt,
                     mark options={fill=white, line width=.75pt}},
  legend/.style={frame, fill=white, anchor=north east, inner xsep=4pt,
                 inner ysep=1.25pt, text height=6.7pt, text depth=2pt,
                 font=\fontsize{7.5}{8.5}\selectfont},
  panel/.style={anchor=north, yshift=-16.5pt, font=\small}
]
\begin{scope}[y=1.375pt]
  \foreach \tick in {0,20,...,80}{
    \draw[grid line] (0,\tick) -- (5,\tick);
    \node[left=3pt] at (0,\tick) {\tick};
  }
  \foreach \i/\interval in {0/21--40,1/41--60,2/61--80,3/81--100,4/101--120}{
    \draw[grid line] (\i+.5,0) -- (\i+.5,80);
    \node[below=4.5pt] at (\i+.5,0) {\interval};
  }
  \draw[frame] (0,0) rectangle (5,80);
  \node[rotate=90] at ([xshift=-19pt]0,40) {Update energy captured (\%)};
  \node[below left=4.5pt and 3pt] at (0,0) {Steps};
  \node[panel] at (2.5,0) {(a) Persistence of early LoRA directions};

  \draw[reference] plot coordinates
    {(.5,12.460) (1.5,12.389) (2.5,12.316) (3.5,12.236) (4.5,12.113)};
  \draw[input series] plot coordinates
    {(.5,67.251) (1.5,65.173) (2.5,64.966) (3.5,63.672) (4.5,65.839)};
  \draw[comparison] plot coordinates
    {(.5,43.043) (1.5,30.413) (2.5,20.124) (3.5,12.941) (4.5,10.499)};
  \node[legend] at ([shift={(-3pt,-3pt)}]5,80) {%
    \tikz[baseline=-2.3pt]\draw[input series] plot[mark indices={2}] coordinates {(0,0) (6pt,0) (12pt,0)};
    Input\quad
    \tikz[baseline=-2.3pt]\draw[comparison] plot[mark indices={2}] coordinates {(0,0) (6pt,0) (12pt,0)};
    Output\quad
    \tikz[baseline=-2.3pt]\draw[reference] (0,0) -- (12pt,0);
    Random input};
\end{scope}

\begin{scope}[xshift=262pt, yshift=22pt, y=4.4pt]
  \foreach \tick in {-5,0,...,20}{
    \draw[grid line] (0,\tick) -- (5,\tick);
    \node[left=3pt] at (0,\tick) {$\tick$};
  }
  \draw[reference] (0,0) -- (5,0);
  \foreach \seed/\fixed/\learned [count=\i from 0] in {
    104/10.318/2.734, 105/18.779/-1.708, 106/9.513/-.475,
    107/12.819/-2.080, 108/10.686/2.117}{
    \pgfmathsetmacro{\pos}{\i+.5}
    \draw[grid line] (\pos,-5) -- (\pos,20);
    \draw[black!50, line width=.6pt] (\pos,\learned) -- (\pos,\fixed);
    \draw[input series] plot coordinates {(\pos,\fixed)};
    \draw[comparison] plot coordinates {(\pos,\learned)};
    \node[below=4.5pt] at (\pos,-5) {\seed};
  }
  \draw[frame] (0,-5) rectangle (5,20);
  \node[rotate=90] at ([xshift=-19pt]0,7.5) {Gain in Combined ($\times 10^{-3}$)};
  \node[below left=4.5pt and 3pt] at (0,-5) {Seed};
  \node[panel] at (2.5,-5) {(b) Rank-four LoRA after 960 updates};
  \node[legend] at ([shift={(-3pt,-3pt)}]5,20) {%
    \tikz[baseline=-2.3pt]\draw[input series] plot coordinates {(0,0)};
    Fixed BP basis\quad
    \tikz[baseline=-2.3pt]\draw[comparison] plot coordinates {(0,0)};
    Both factors learned};
\end{scope}
\end{tikzpicture}}
\caption{\textbf{Early input directions persist and improve forward search.}
(a) The input basis from the first 20 backpropagation steps captures about two thirds of the update energy in each later window. The share captured by the output basis falls from 43.0\% to 10.5\%.
(b) Fixing the early input basis improves Combined over the fixed random baseline (zero line) on all five seeds. Learning both factors does so on two.}
\label{fig:prior_and_time}
\end{figure*}
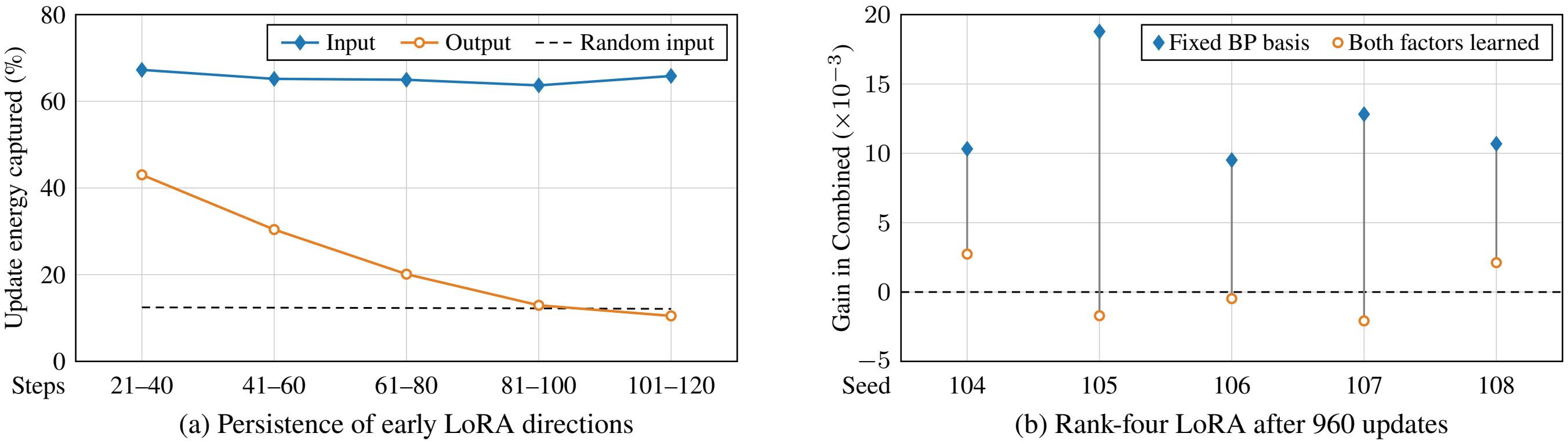

\noindent\textbf{Agreement during training.}
At each update through 98.7 GPU-hours (\cref{tab:main_fewstep}b), we split 64 prompts by index parity.
We measure the cosine between the two 32-dimensional mean vote vectors for each standardized scorer and for their combination before projection and momentum.

\begin{table}[!ht]
\centering
\caption{\textbf{Split-half vote cosines in one four-step run.} We show the first, middle and last of 19 synchronization windows. Each window averages 27 local updates on each of three workers.}
\label{tab:sd_vote_agreement}
\small
\setlength{\tabcolsep}{3pt}
\renewcommand{\arraystretch}{1.12}
\begin{tabular*}{\linewidth}{@{\extracolsep{\fill}}lrrrr@{}}
\toprule
Local steps & Combined votes & HPSv2.1 & PickScore & CLIP \\
\midrule
1--27 & 0.1741 & 0.3452 & 0.1535 & 0.0420 \\
244--270 & 0.0099 & 0.2559 & 0.1446 & 0.0410 \\
487--513 & 0.0199 & 0.2391 & 0.1222 & 0.0582 \\
\midrule
All 513 steps & 0.0541 & 0.2656 & 0.1531 & 0.0529 \\
\bottomrule
\end{tabular*}
\end{table}

In the middle window, the combined cosine approaches zero while HPSv2.1 and PickScore retain positive agreement (\cref{tab:sd_vote_agreement}).
This single run measures vote consistency. It cannot establish gradient alignment, an SNR advantage over random bases or a single-step reward gain.

\subsection{Rank-Four LoRA with Fixed Inputs}
\label{app:ledger:rank4_seeds}

After 20 backpropagation steps with rank-32 LoRA, we decompose the cumulative change in each attention weight matrix.
The top four right and left singular vectors define the input and output bases, respectively.
We project each later update onto each basis and average the fraction of squared Frobenius norm retained over 20-step windows (\cref{fig:prior_and_time}a).
Over steps 101--120, the input basis captures 65.8\% of the update energy and the output basis captures 10.5\%.
In that window, four random directions in the initial 32-dimensional input space would capture 12.1\% in expectation (dashed line).

We use rank-four LoRA on 191 attention matrices. We fix the input factor $\bm A$ to the early or a random basis~\citep{zhang2023lorafa,zhu2024asymmetry} and learn the output factor $\bm B$ with ES.
A third setting alternates updates to $\bm A$ and $\bm B$ from the same random basis.
For each seed (104--108), all three settings use 960 ES updates on HPSv2.1 with four CPS calls and 512 images per update.

On 800 DrawBench images, the mean Combined gain over the fixed random baseline is 0.0124 with the early input basis and 0.0001 when learning both factors (\cref{fig:prior_and_time}b).
The early basis raises mean HPSv3++ from 10.82 to 11.68 but lowers UnifiedReward from 3.554 to 3.534.

Under this budget, choosing the input basis before search yields a larger gain than learning it during search. Only this diagnostic uses backpropagation to select the basis. \ours{} uses pretrained weights.

\subsection{Controlled MMDiT at Width 128}
\label{app:ledger:toy}

\noindent\textbf{Task.}
Each of four prompt classes specifies an arc of radius 2 and angular half-width $0.30$ radians, with centers spaced $\pi/2$ apart.
Let $r_{\rm arc}$ be the radius in the first two coordinates, $\delta_{\rm ang}$ the angular distance to the target interval and $m_{\perp}$ the mean square of the other 62 coordinates. Set $d_{\rm arc}^2=(r_{\rm arc}-2)^2+4\delta_{\rm ang}^2$. The reward is
\[
\begin{aligned}
 R={}&\left(0.75\,e^{-d_{\rm arc}^2/(2\cdot0.30^2)}+0.25\,e^{-d_{\rm arc}^2/(2\cdot1.25^2)}\right)\\
 &\times e^{-m_{\perp}/(2\cdot0.045^2)} .
\end{aligned}
\]
A hit requires $|r_{\rm arc}-2|<0.42$ and angular distance below $0.45$ from the center.
We evaluate 500 examples per class. The scatterplots show seed 42.

\noindent\textbf{Training.}
Each update tests 32 pairs on 16 examples. We target relative squared velocity change $0.012$ and halve a step if any call exceeds $0.024$ on average, allowing seven trials.
The single backpropagation run uses AdamW~\citep{loshchilov2019adamw} on all weights with 16 examples per update, learning rate $3\times10^{-4}$, weight decay $10^{-4}$ and gradient clipping at norm one. The curves match update counts but differ in compute per update.

\noindent\textbf{Probes at initialization.}
We fix the prompt bank (seed 2026) and draw four frames of $K=32$ orthogonal probes for each of four blocks (seed 100).
All three bases share the $a_j$ schedule in \cref{app:ledger:settings} and two independent batches of 64 examples (16 per class). Seeds 999 and 1000 set token permutations and noise for batches $A$ and $B$.
Each probe has norm $\sqrt{\dparam}$, so radius $10^{-3}\sqrt{1000/\dparam}$ keeps the displacement norm fixed.
The random control replaces both singular frames with random orthonormal frames and retains the singular values and mixing layout.

\noindent\textbf{Vote signal and update alignment.}
For each frame $f$, we compute the 32 mean raw gaps $\bm\delta_{A,f},\bm\delta_{B,f}$ on the same two batches. By \cref{eq:vote_power}, we estimate the mean signal-to-noise ratio (SNR) as
\[
 \widehat{\mathrm{SNR}}=\frac{1}{16}\sum_{f=1}^{16}
 \frac{\bm\delta_{A,f}^\top\bm\delta_{B,f}}
 {\max\!\left(\tfrac12\|\bm\delta_{A,f}-\bm\delta_{B,f}\|_2^2,\,32\cdot10^{-12}\right)} .
\]
We average cosines over frames in coefficient and weight space (\cref{fig:subspace_analysis}f). In weight space we compare the update on batch $A$ with its gradient for a change shared across calls.

\begin{table}[!ht]
\centering
\caption{\textbf{Controlled model at initialization and update 100.}
Capture uses shared weights (\cref{tab:response_split}). Cosines and SNR use initial blockwise probes. Reward averages seeds 42--44 at update 100.}
\label{tab:toy_vote_signal}
\footnotesize
\setlength{\tabcolsep}{2pt}
\renewcommand{\arraystretch}{1.15}
\begin{tabular*}{\linewidth}{@{\extracolsep{\fill}}lrrrrr@{}}
\toprule
& & \multicolumn{2}{c}{Update cosine} & & \\
\cmidrule(lr){3-4}
Search space & Capture & Coeff. & Weights & Vote SNR & Reward \\
\midrule
Random with mixing & 0.223\% & 0.2413 & 0.0095 & 1.97 & 0.661 \\
Pretrained diagonal & 9.28\% & \textbf{0.4404} & \textbf{0.1346} & \textbf{32.77} & 0.829 \\
Pretrained with mixing & \textbf{15.62\%} & 0.2404 & 0.1040 & 10.02 & \textbf{0.870} \\
\bottomrule
\end{tabular*}
\end{table}

With mixing, the pretrained basis improves weight-space cosine by $10.9\times$ and vote SNR by $5.1\times$ over the matched random basis (\cref{tab:toy_vote_signal}).
Diagonal scaling alone gives the highest initial SNR, yet mixing achieves higher reward after 100 updates.

\onecolumn
\section{Qualitative Results}
\subsection{Multi-Step SD3.5-Medium on DrawBench}
\label{app:ledger:qualitative}

\newcommand{\multistepgrid}[1]{%
  \begingroup
  \footnotesize\color{rdInk}
  \setlength{\tabcolsep}{0pt}
  \begin{tabular*}{\linewidth}{@{\extracolsep{\fill}}>{\raggedright\arraybackslash}m{.19\linewidth}ccccc@{}}
    \textbf{Prompt} & Base & FlowGRPO Fast & GRPO-Guard & DiffusionNFT & \textcolor{rdTeal}{\textbf{\ours{}}}\\[4pt]
    #1
  \end{tabular*}%
  \endgroup}

\begin{figure}[!ht]
\centering
\multistepgrid{%
  A blue bird and a brown bear
    & \raisebox{-.5\height}{\includegraphics[width=.154\linewidth]{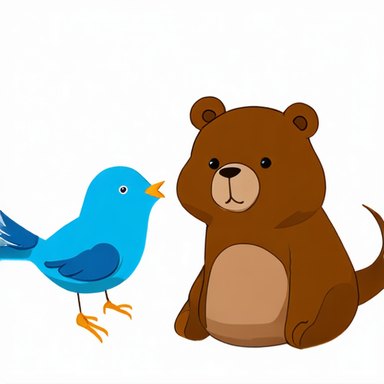}}
    & \raisebox{-.5\height}{\includegraphics[width=.154\linewidth]{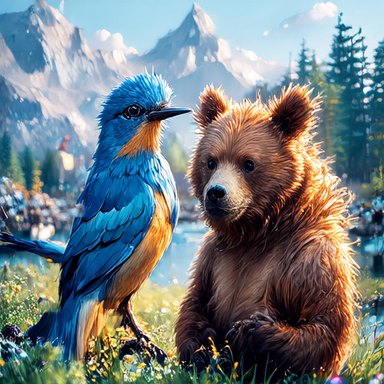}}
    & \raisebox{-.5\height}{\includegraphics[width=.154\linewidth]{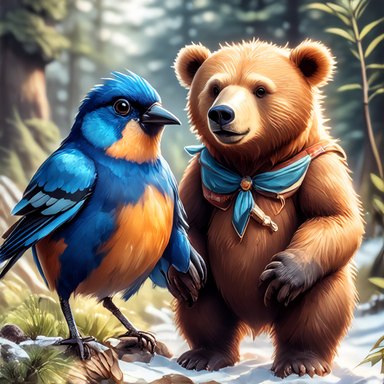}}
    & \raisebox{-.5\height}{\includegraphics[width=.154\linewidth]{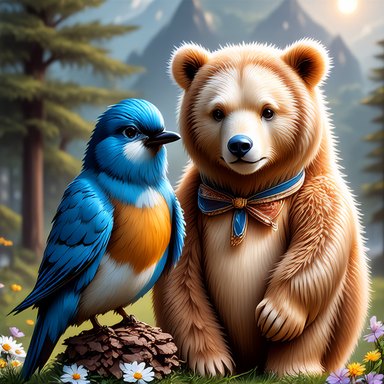}}
    & \raisebox{-.5\height}{\includegraphics[width=.154\linewidth]{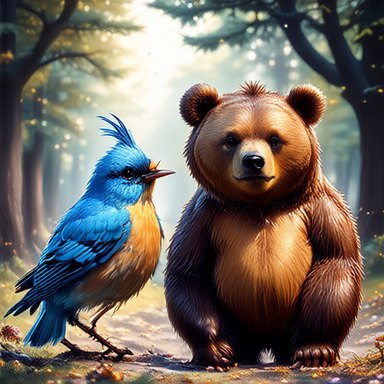}}\\\noalign{\vskip 2pt}
  A brown bird and a blue bear
    & \raisebox{-.5\height}{\includegraphics[width=.154\linewidth]{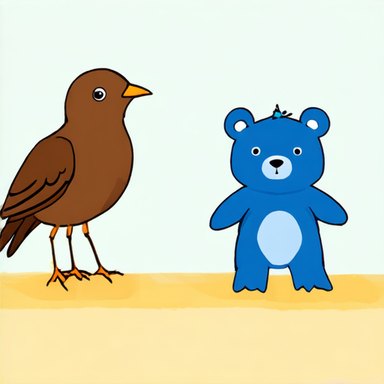}}
    & \raisebox{-.5\height}{\includegraphics[width=.154\linewidth]{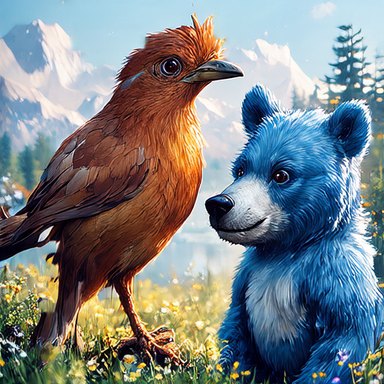}}
    & \raisebox{-.5\height}{\includegraphics[width=.154\linewidth]{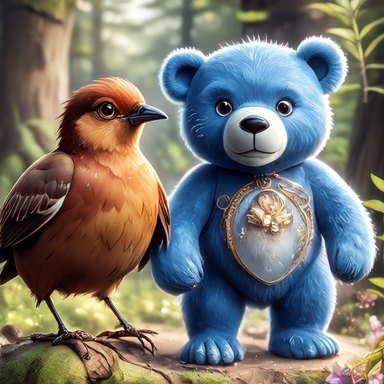}}
    & \raisebox{-.5\height}{\includegraphics[width=.154\linewidth]{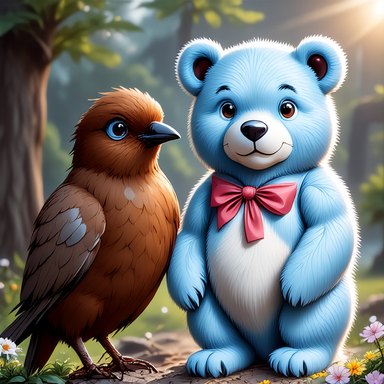}}
    & \raisebox{-.5\height}{\includegraphics[width=.154\linewidth]{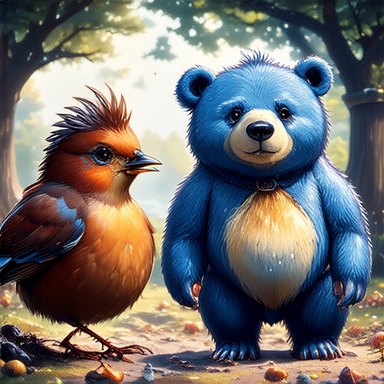}}\\\noalign{\vskip 2pt}
  Two cars on the street
    & \raisebox{-.5\height}{\includegraphics[width=.154\linewidth]{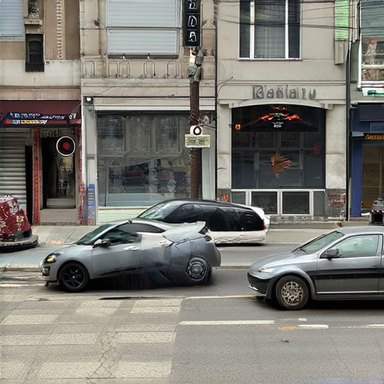}}
    & \raisebox{-.5\height}{\includegraphics[width=.154\linewidth]{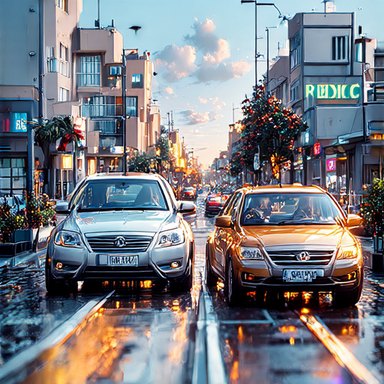}}
    & \raisebox{-.5\height}{\includegraphics[width=.154\linewidth]{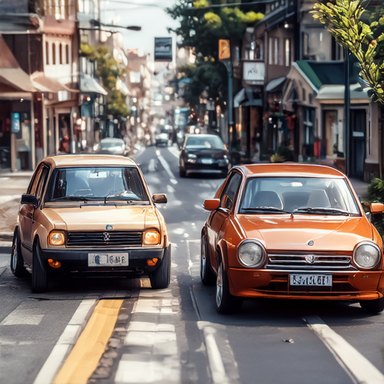}}
    & \raisebox{-.5\height}{\includegraphics[width=.154\linewidth]{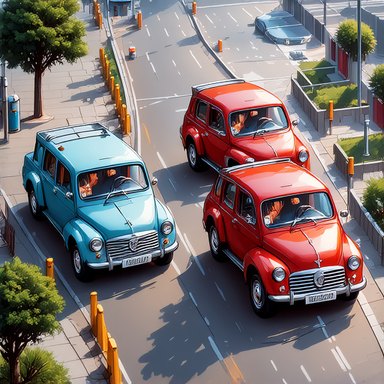}}
    & \raisebox{-.5\height}{\includegraphics[width=.154\linewidth]{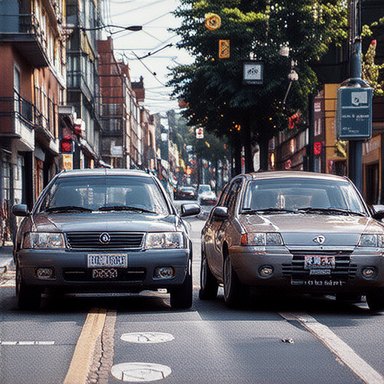}}\\\noalign{\vskip 2pt}
  A sphere made of kitchen tile
    & \raisebox{-.5\height}{\includegraphics[width=.154\linewidth]{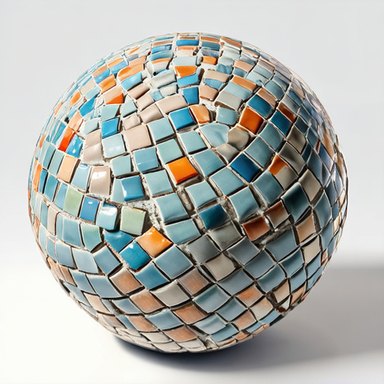}}
    & \raisebox{-.5\height}{\includegraphics[width=.154\linewidth]{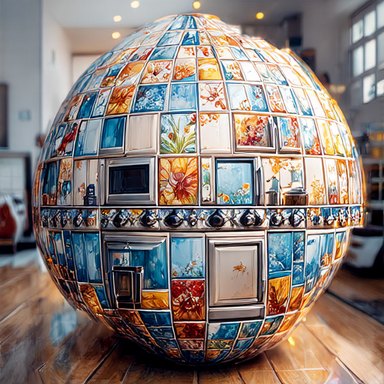}}
    & \raisebox{-.5\height}{\includegraphics[width=.154\linewidth]{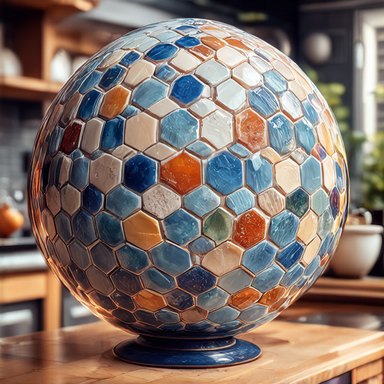}}
    & \raisebox{-.5\height}{\includegraphics[width=.154\linewidth]{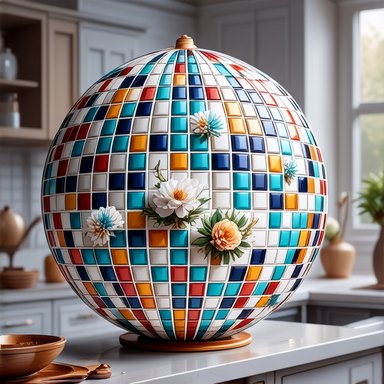}}
    & \raisebox{-.5\height}{\includegraphics[width=.154\linewidth]{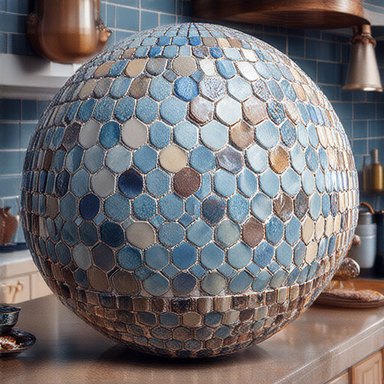}}\\\noalign{\vskip 2pt}
  A bicycle on top of a boat
    & \raisebox{-.5\height}{\includegraphics[width=.154\linewidth]{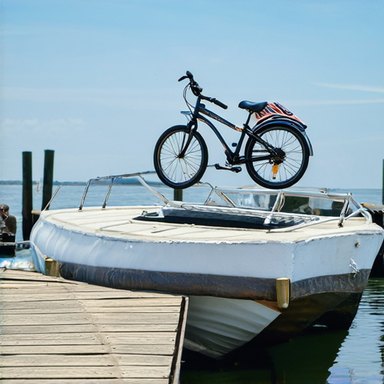}}
    & \raisebox{-.5\height}{\includegraphics[width=.154\linewidth]{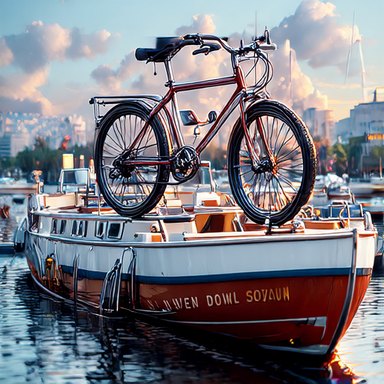}}
    & \raisebox{-.5\height}{\includegraphics[width=.154\linewidth]{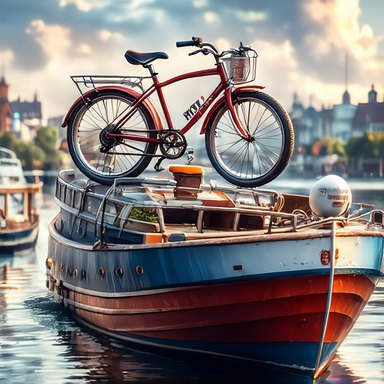}}
    & \raisebox{-.5\height}{\includegraphics[width=.154\linewidth]{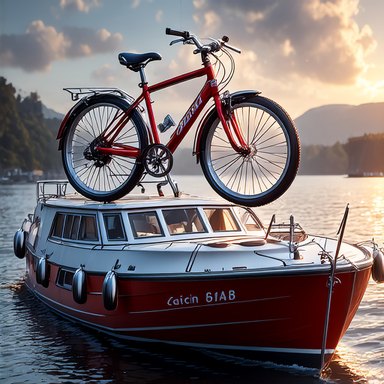}}
    & \raisebox{-.5\height}{\includegraphics[width=.154\linewidth]{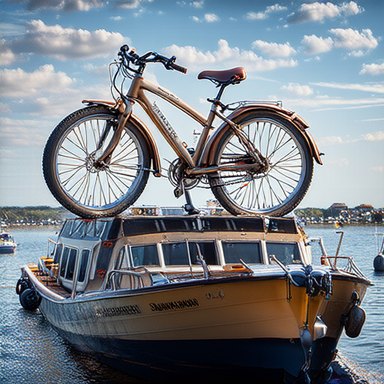}}\\\noalign{\vskip 2pt}
  An umbrella on top of a spoon
    & \raisebox{-.5\height}{\includegraphics[width=.154\linewidth]{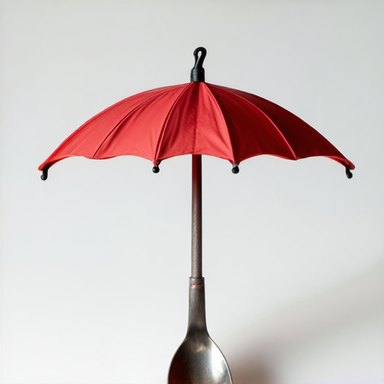}}
    & \raisebox{-.5\height}{\includegraphics[width=.154\linewidth]{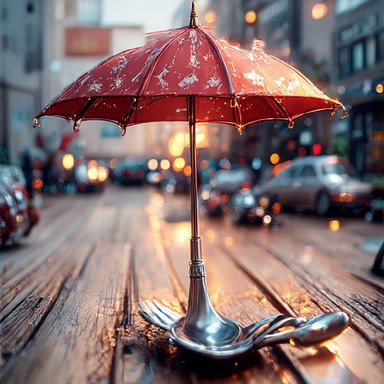}}
    & \raisebox{-.5\height}{\includegraphics[width=.154\linewidth]{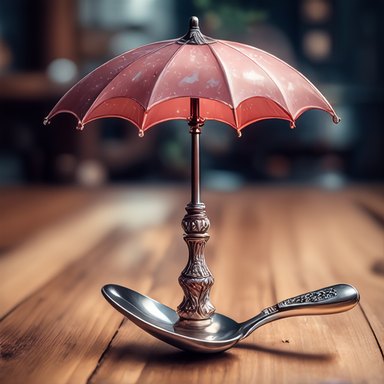}}
    & \raisebox{-.5\height}{\includegraphics[width=.154\linewidth]{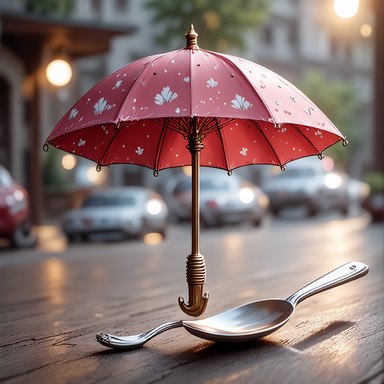}}
    & \raisebox{-.5\height}{\includegraphics[width=.154\linewidth]{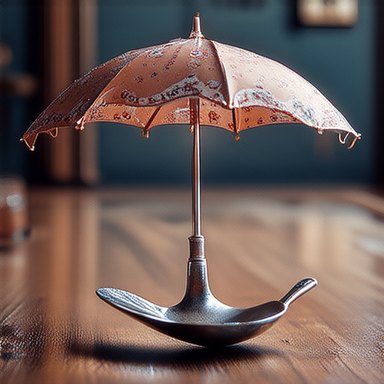}}\\\noalign{\vskip 2pt}
  A couch on the left of a chair
    & \raisebox{-.5\height}{\includegraphics[width=.154\linewidth]{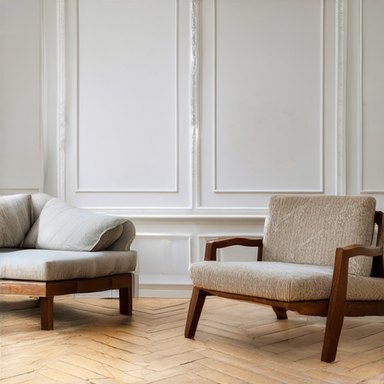}}
    & \raisebox{-.5\height}{\includegraphics[width=.154\linewidth]{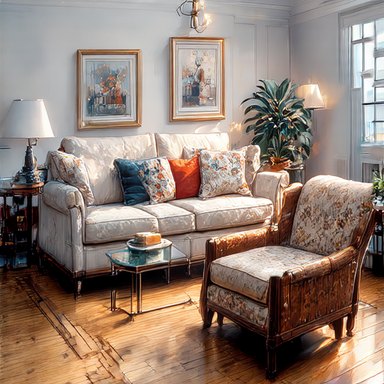}}
    & \raisebox{-.5\height}{\includegraphics[width=.154\linewidth]{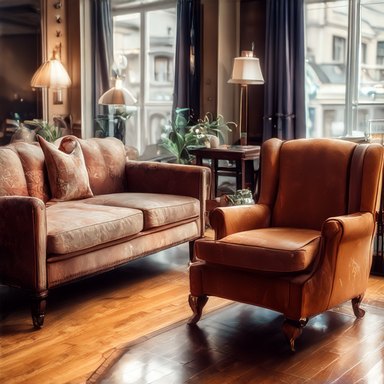}}
    & \raisebox{-.5\height}{\includegraphics[width=.154\linewidth]{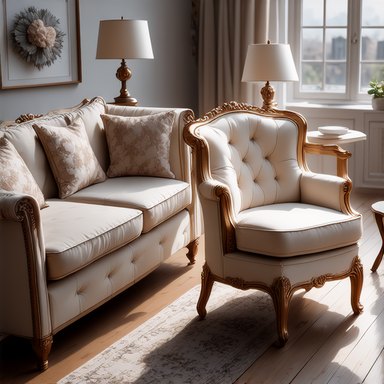}}
    & \raisebox{-.5\height}{\includegraphics[width=.154\linewidth]{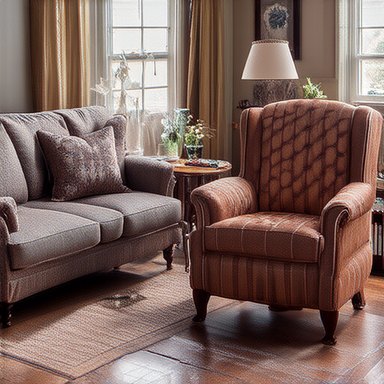}}\\\noalign{\vskip 2pt}
}
\caption{\textbf{Color, count and spatial relations.}
Each row compares the checkpoints in \cref{tab:main_fewstep}a on one DrawBench prompt using 40 Euler steps at guidance 4.5.}
\label{fig:app_qualitative_extra}
\end{figure}

\clearpage
\subsection*{Multi-Step SD3.5-Medium on DrawBench (continued)}
\begin{figure}[!ht]
\centering
\multistepgrid{%
  A fisheye view of a turtle in a forest
    & \raisebox{-.5\height}{\includegraphics[width=.154\linewidth]{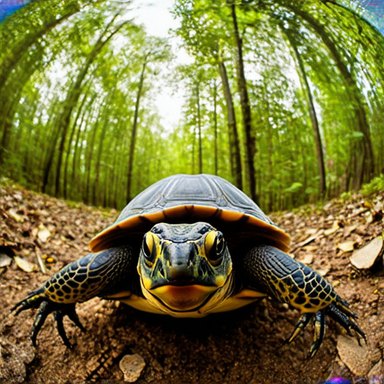}}
    & \raisebox{-.5\height}{\includegraphics[width=.154\linewidth]{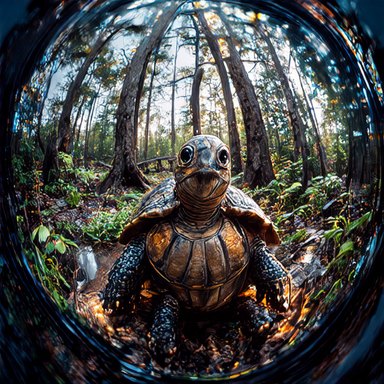}}
    & \raisebox{-.5\height}{\includegraphics[width=.154\linewidth]{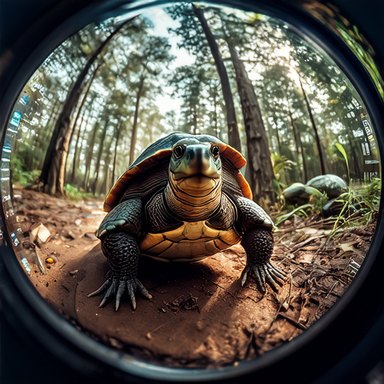}}
    & \raisebox{-.5\height}{\includegraphics[width=.154\linewidth]{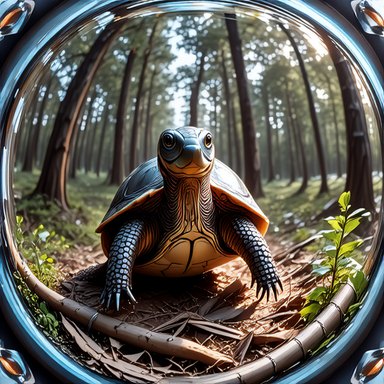}}
    & \raisebox{-.5\height}{\includegraphics[width=.154\linewidth]{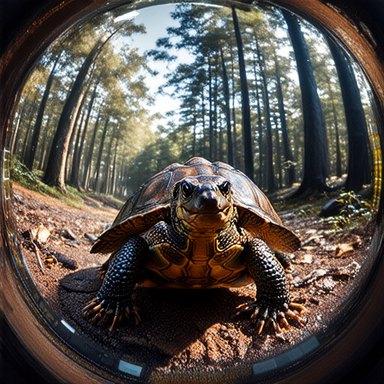}}\\\noalign{\vskip 2pt}
  A yellow and black bus in the rainforest
    & \raisebox{-.5\height}{\includegraphics[width=.154\linewidth]{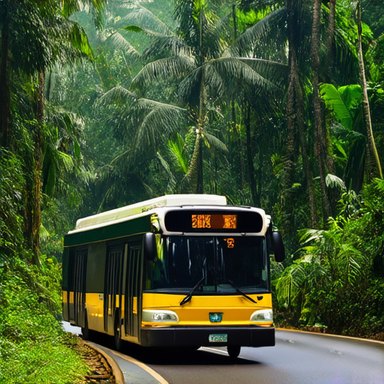}}
    & \raisebox{-.5\height}{\includegraphics[width=.154\linewidth]{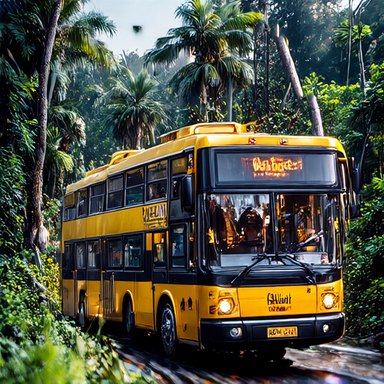}}
    & \raisebox{-.5\height}{\includegraphics[width=.154\linewidth]{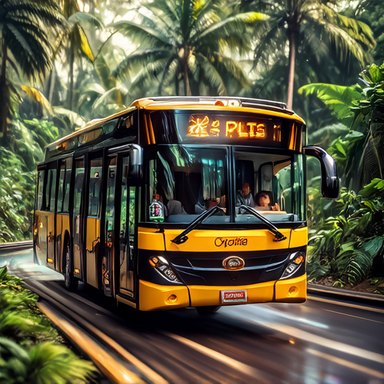}}
    & \raisebox{-.5\height}{\includegraphics[width=.154\linewidth]{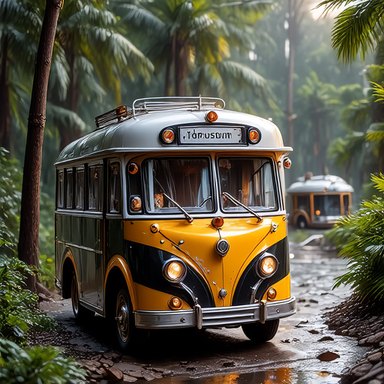}}
    & \raisebox{-.5\height}{\includegraphics[width=.154\linewidth]{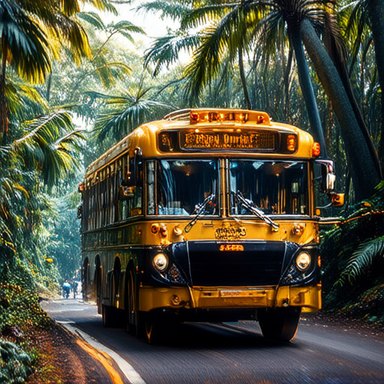}}\\\noalign{\vskip 2pt}
  A man in the shadow of a maple tree in January
    & \raisebox{-.5\height}{\includegraphics[width=.154\linewidth]{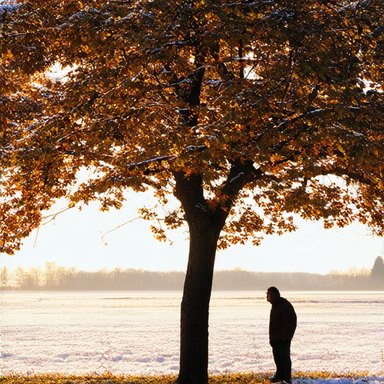}}
    & \raisebox{-.5\height}{\includegraphics[width=.154\linewidth]{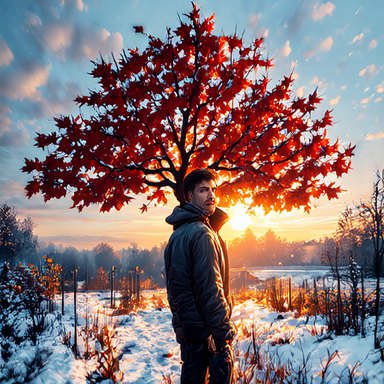}}
    & \raisebox{-.5\height}{\includegraphics[width=.154\linewidth]{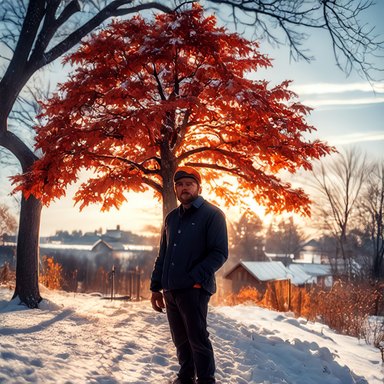}}
    & \raisebox{-.5\height}{\includegraphics[width=.154\linewidth]{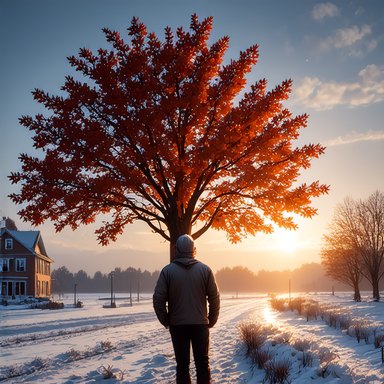}}
    & \raisebox{-.5\height}{\includegraphics[width=.154\linewidth]{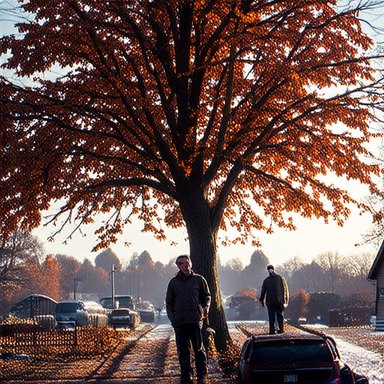}}\\\noalign{\vskip 2pt}
  An abandoned industrial site during a storm
    & \raisebox{-.5\height}{\includegraphics[width=.154\linewidth]{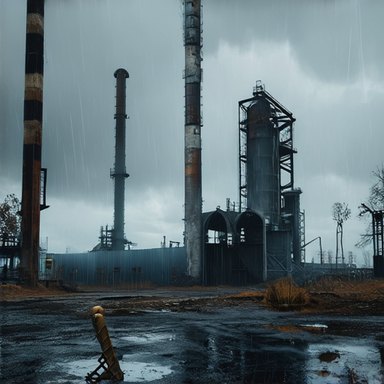}}
    & \raisebox{-.5\height}{\includegraphics[width=.154\linewidth]{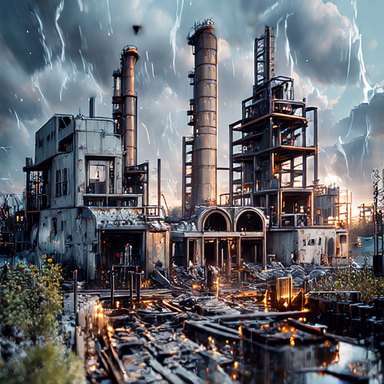}}
    & \raisebox{-.5\height}{\includegraphics[width=.154\linewidth]{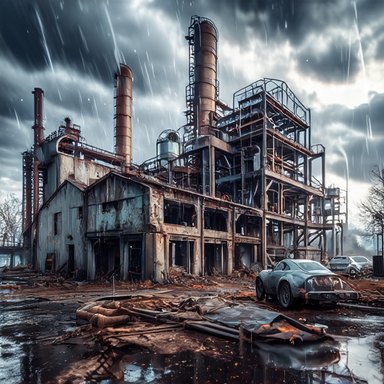}}
    & \raisebox{-.5\height}{\includegraphics[width=.154\linewidth]{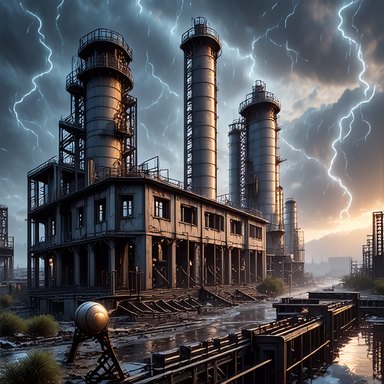}}
    & \raisebox{-.5\height}{\includegraphics[width=.154\linewidth]{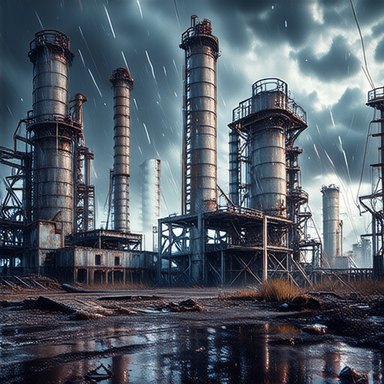}}\\\noalign{\vskip 2pt}
  A mouse using a mushroom as an umbrella
    & \raisebox{-.5\height}{\includegraphics[width=.154\linewidth]{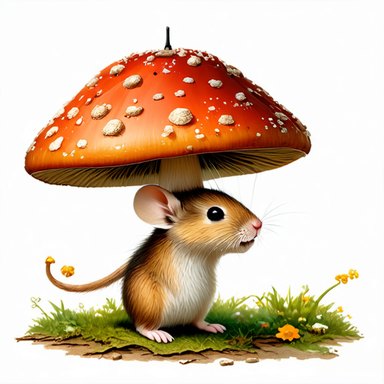}}
    & \raisebox{-.5\height}{\includegraphics[width=.154\linewidth]{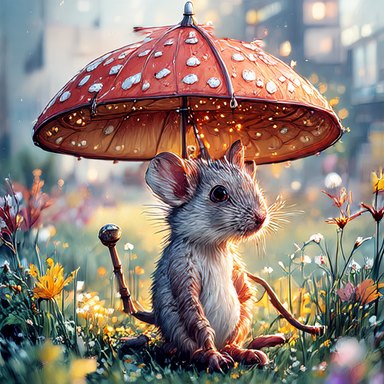}}
    & \raisebox{-.5\height}{\includegraphics[width=.154\linewidth]{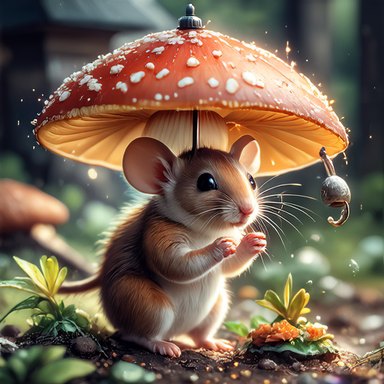}}
    & \raisebox{-.5\height}{\includegraphics[width=.154\linewidth]{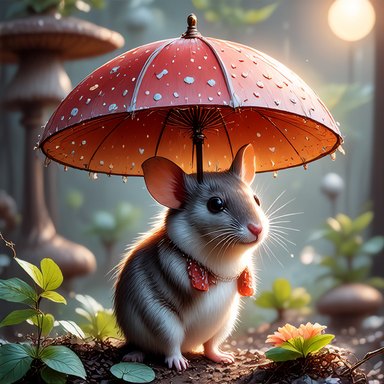}}
    & \raisebox{-.5\height}{\includegraphics[width=.154\linewidth]{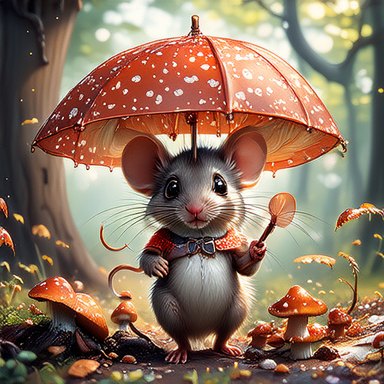}}\\\noalign{\vskip 2pt}
  A transatlantic bridge from a bird's-eye view
    & \raisebox{-.5\height}{\includegraphics[width=.154\linewidth]{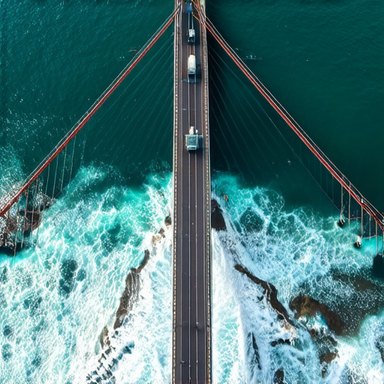}}
    & \raisebox{-.5\height}{\includegraphics[width=.154\linewidth]{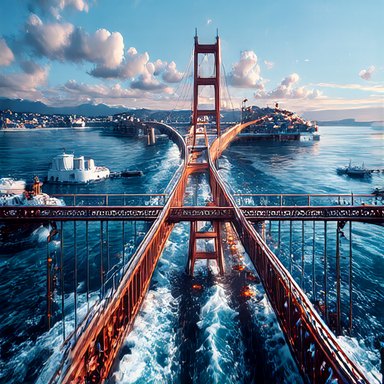}}
    & \raisebox{-.5\height}{\includegraphics[width=.154\linewidth]{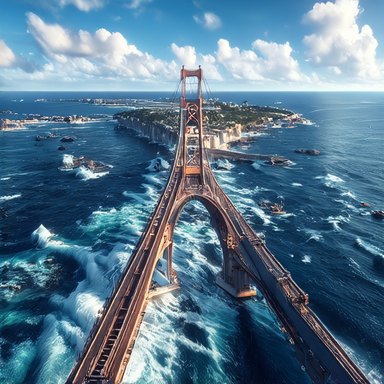}}
    & \raisebox{-.5\height}{\includegraphics[width=.154\linewidth]{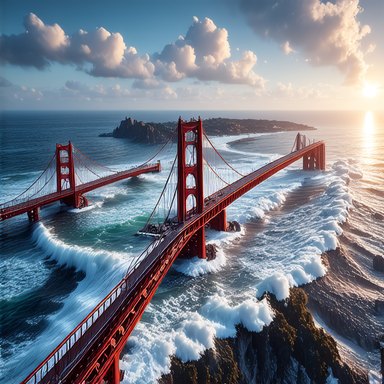}}
    & \raisebox{-.5\height}{\includegraphics[width=.154\linewidth]{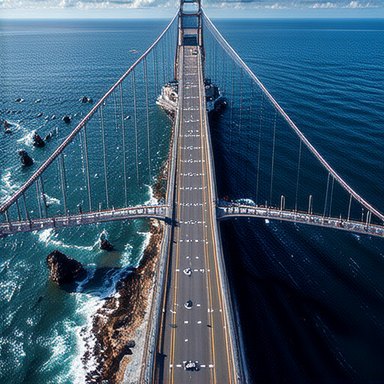}}\\\noalign{\vskip 2pt}
  A baby sloth in a knit hat using a laptop
    & \raisebox{-.5\height}{\includegraphics[width=.154\linewidth]{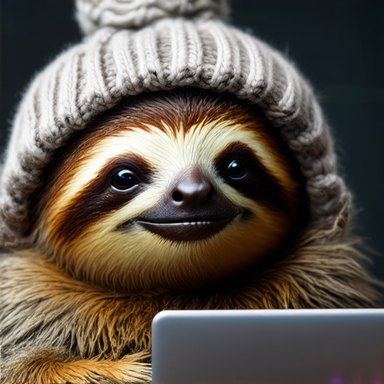}}
    & \raisebox{-.5\height}{\includegraphics[width=.154\linewidth]{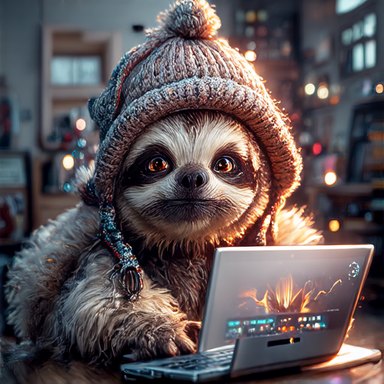}}
    & \raisebox{-.5\height}{\includegraphics[width=.154\linewidth]{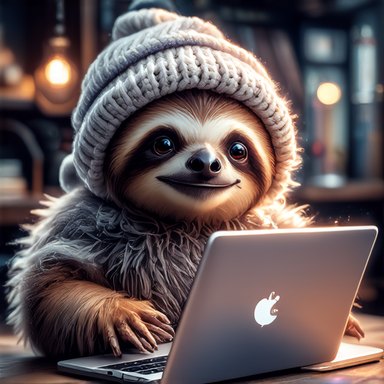}}
    & \raisebox{-.5\height}{\includegraphics[width=.154\linewidth]{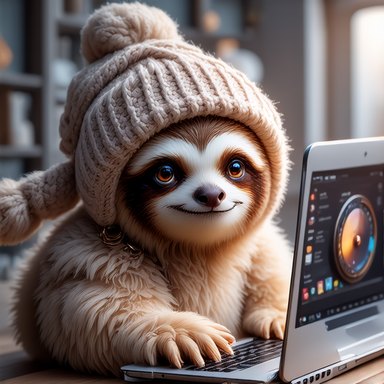}}
    & \raisebox{-.5\height}{\includegraphics[width=.154\linewidth]{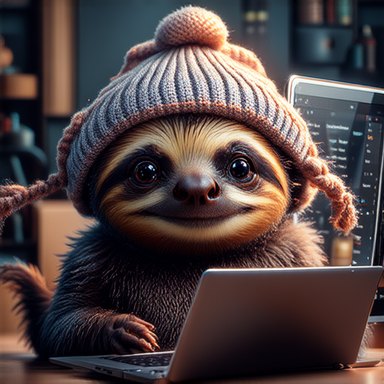}}\\\noalign{\vskip 2pt}
}
\caption{\textbf{Perspective and interactions.}
We use the same five checkpoints and 40-step sampler as in \cref{fig:app_qualitative_extra}. Each row holds the prompt fixed.}
\label{fig:app_multi_scenes}
\end{figure}

\clearpage
\subsection{Four-Step SD3.5-Medium on DrawBench}
\label{app:ledger:fewstep}

\begin{figure}[!ht]
\centering
\fourstepgrid{%
  \shortstack{A blue bird and\\a brown bear} &
  \shortstack{A brown bird and\\a blue bear} &
  \shortstack{A sphere made\\of kitchen tile} &
  \shortstack{A bicycle on\\top of a boat} &
  \shortstack{A white car and\\a red sheep} &
  \shortstack{A banana to the\\left of an apple}%
}{%
  AC-DMD
    & \raisebox{-.5\height}{\includegraphics[width=.147\linewidth]{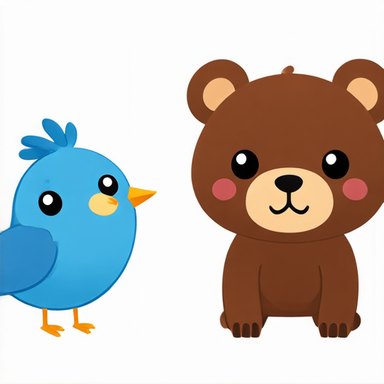}}
    & \raisebox{-.5\height}{\includegraphics[width=.147\linewidth]{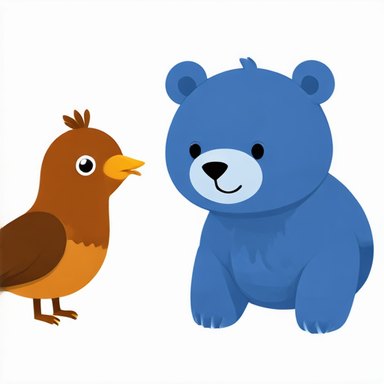}}
    & \raisebox{-.5\height}{\includegraphics[width=.147\linewidth]{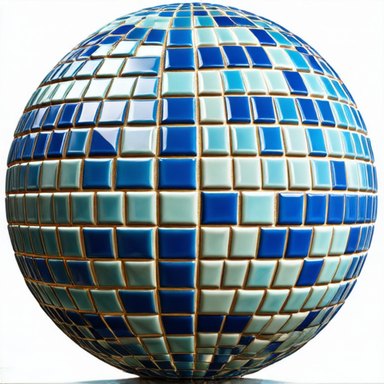}}
    & \raisebox{-.5\height}{\includegraphics[width=.147\linewidth]{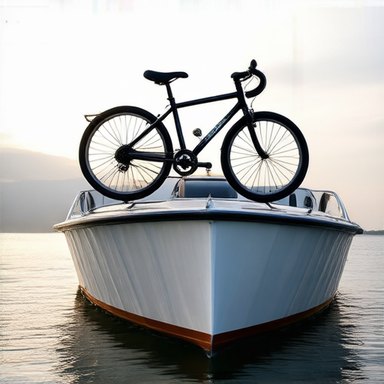}}
    & \raisebox{-.5\height}{\includegraphics[width=.147\linewidth]{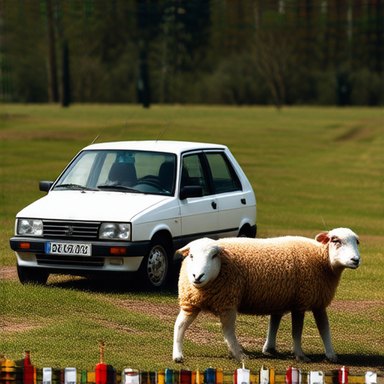}}
    & \raisebox{-.5\height}{\includegraphics[width=.147\linewidth]{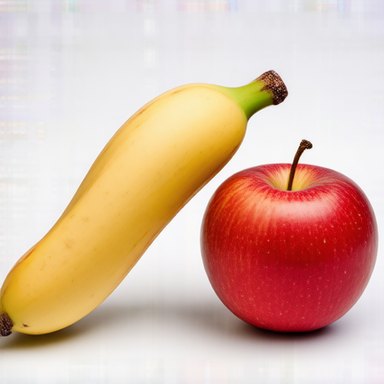}}\\\noalign{\vskip 2pt}
  RTDMD
    & \raisebox{-.5\height}{\includegraphics[width=.147\linewidth]{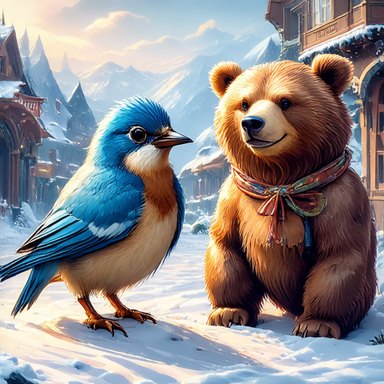}}
    & \raisebox{-.5\height}{\includegraphics[width=.147\linewidth]{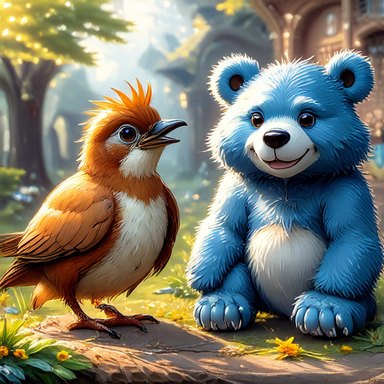}}
    & \raisebox{-.5\height}{\includegraphics[width=.147\linewidth]{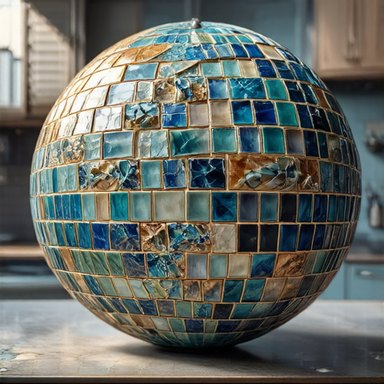}}
    & \raisebox{-.5\height}{\includegraphics[width=.147\linewidth]{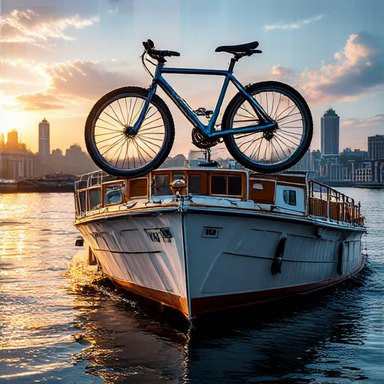}}
    & \raisebox{-.5\height}{\includegraphics[width=.147\linewidth]{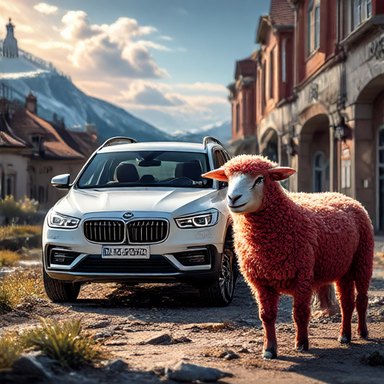}}
    & \raisebox{-.5\height}{\includegraphics[width=.147\linewidth]{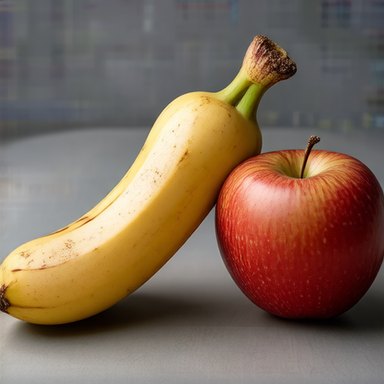}}\\\noalign{\vskip 2pt}
  \textcolor{rdTeal}{\textbf{\ours{}}}
    & \raisebox{-.5\height}{\includegraphics[width=.147\linewidth]{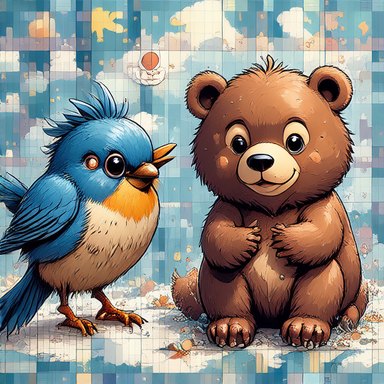}}
    & \raisebox{-.5\height}{\includegraphics[width=.147\linewidth]{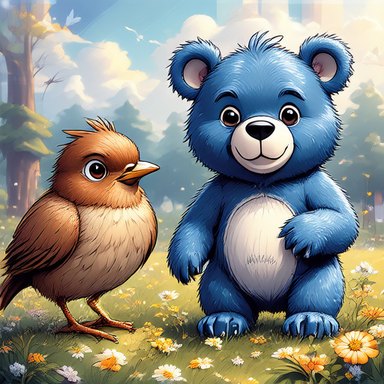}}
    & \raisebox{-.5\height}{\includegraphics[width=.147\linewidth]{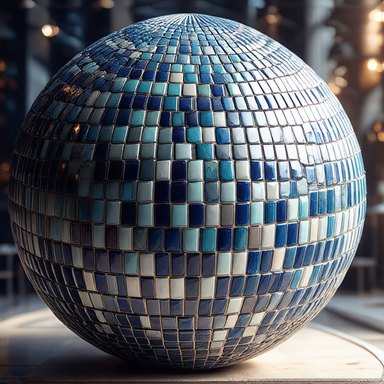}}
    & \raisebox{-.5\height}{\includegraphics[width=.147\linewidth]{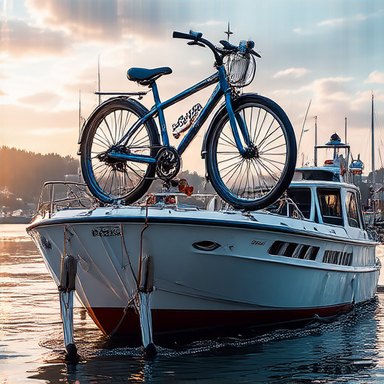}}
    & \raisebox{-.5\height}{\includegraphics[width=.147\linewidth]{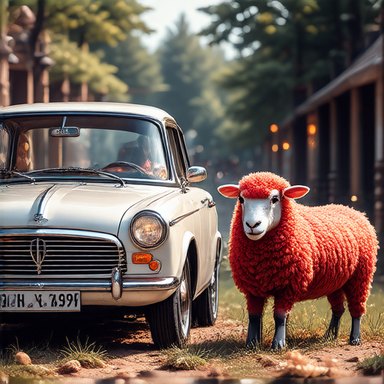}}
    & \raisebox{-.5\height}{\includegraphics[width=.147\linewidth]{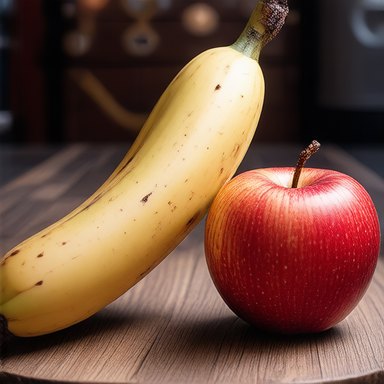}}%
}
\par\vspace{14pt}
\fourstepgrid{%
  \shortstack{A fisheye view\\of a turtle} &
  \shortstack{A bus in the\\rainforest} &
  \shortstack{A kitten licking\\a duckling} &
  \shortstack{An industrial site\\in a storm} &
  \shortstack{A falafel pyramid\\and an eclipse} &
  \shortstack{A baby sloth\\using a laptop}%
}{%
  AC-DMD
    & \raisebox{-.5\height}{\includegraphics[width=.147\linewidth]{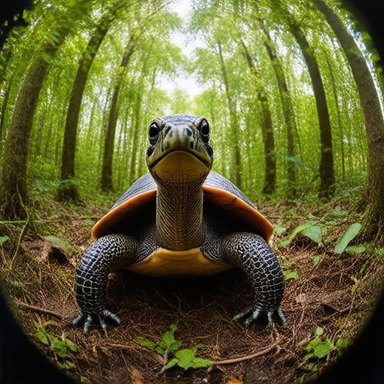}}
    & \raisebox{-.5\height}{\includegraphics[width=.147\linewidth]{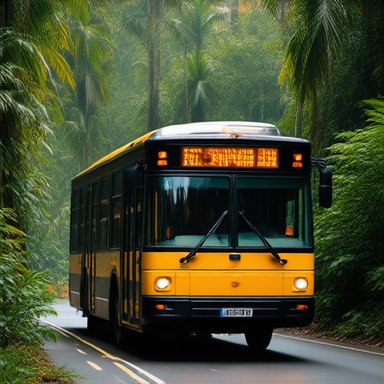}}
    & \raisebox{-.5\height}{\includegraphics[width=.147\linewidth]{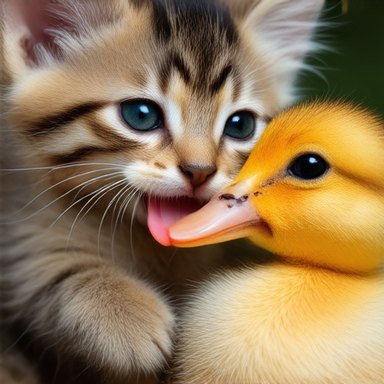}}
    & \raisebox{-.5\height}{\includegraphics[width=.147\linewidth]{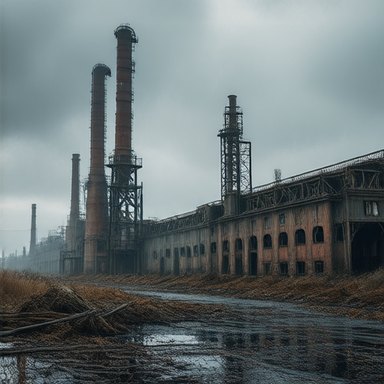}}
    & \raisebox{-.5\height}{\includegraphics[width=.147\linewidth]{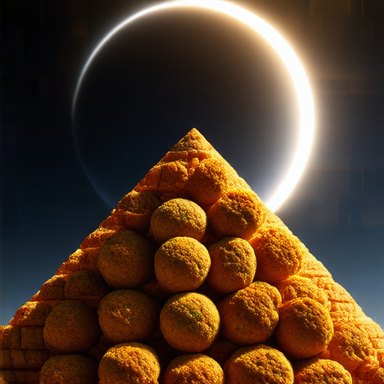}}
    & \raisebox{-.5\height}{\includegraphics[width=.147\linewidth]{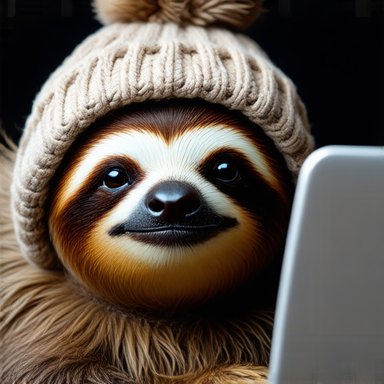}}\\\noalign{\vskip 2pt}
  RTDMD
    & \raisebox{-.5\height}{\includegraphics[width=.147\linewidth]{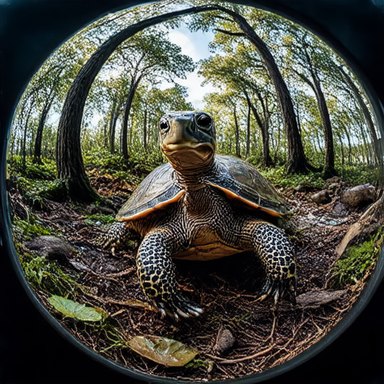}}
    & \raisebox{-.5\height}{\includegraphics[width=.147\linewidth]{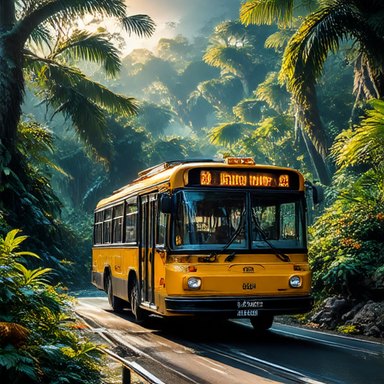}}
    & \raisebox{-.5\height}{\includegraphics[width=.147\linewidth]{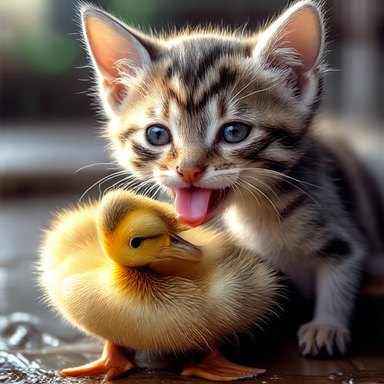}}
    & \raisebox{-.5\height}{\includegraphics[width=.147\linewidth]{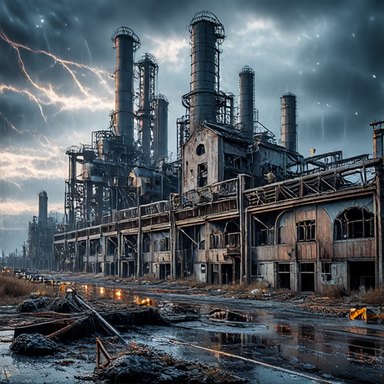}}
    & \raisebox{-.5\height}{\includegraphics[width=.147\linewidth]{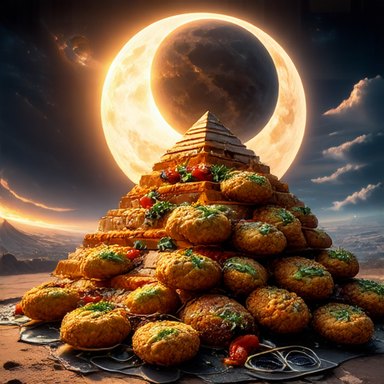}}
    & \raisebox{-.5\height}{\includegraphics[width=.147\linewidth]{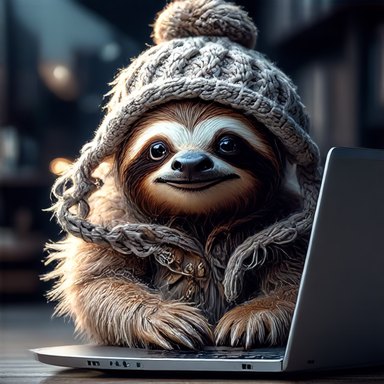}}\\\noalign{\vskip 2pt}
  \textcolor{rdTeal}{\textbf{\ours{}}}
    & \raisebox{-.5\height}{\includegraphics[width=.147\linewidth]{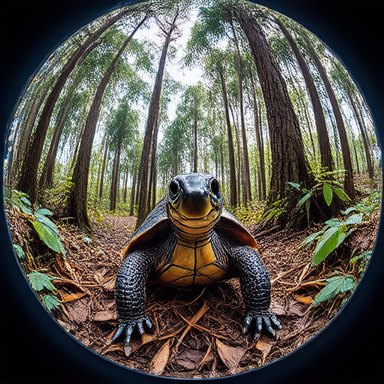}}
    & \raisebox{-.5\height}{\includegraphics[width=.147\linewidth]{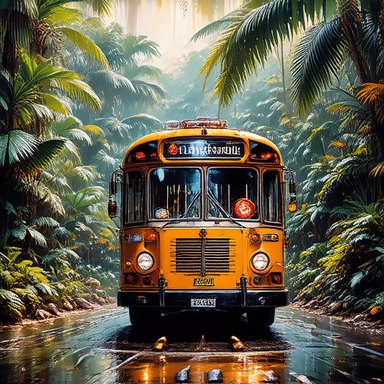}}
    & \raisebox{-.5\height}{\includegraphics[width=.147\linewidth]{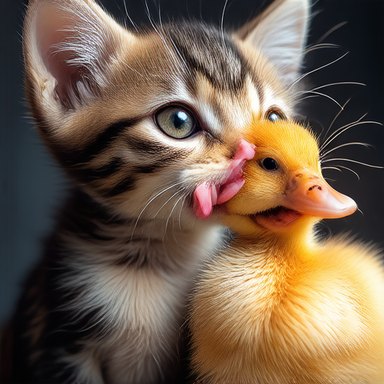}}
    & \raisebox{-.5\height}{\includegraphics[width=.147\linewidth]{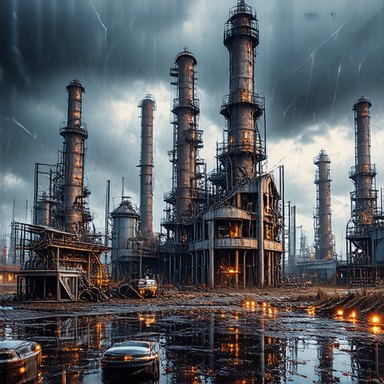}}
    & \raisebox{-.5\height}{\includegraphics[width=.147\linewidth]{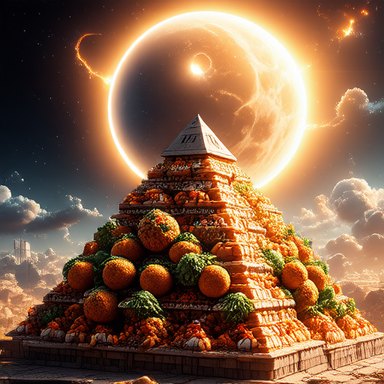}}
    & \raisebox{-.5\height}{\includegraphics[width=.147\linewidth]{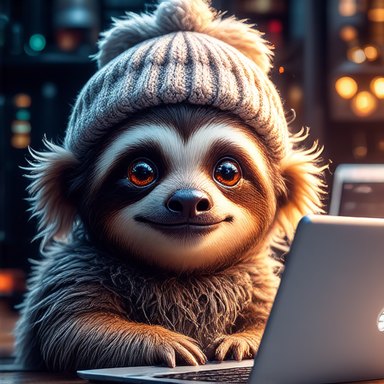}}%
}
\caption{\textbf{Four-step comparisons on DrawBench.}
Each column fixes the prompt and noise seed 42. The three rows use the corresponding samplers and checkpoints from \cref{tab:main_fewstep}b.}
\label{fig:app_four_step}
\end{figure}

\clearpage
\subsection{Base FLUX.3 at 22.4 GPU-Hours}
\label{app:ledger:flux3}

\begin{figure}[!ht]
\centering
\includegraphics[width=0.96\linewidth]{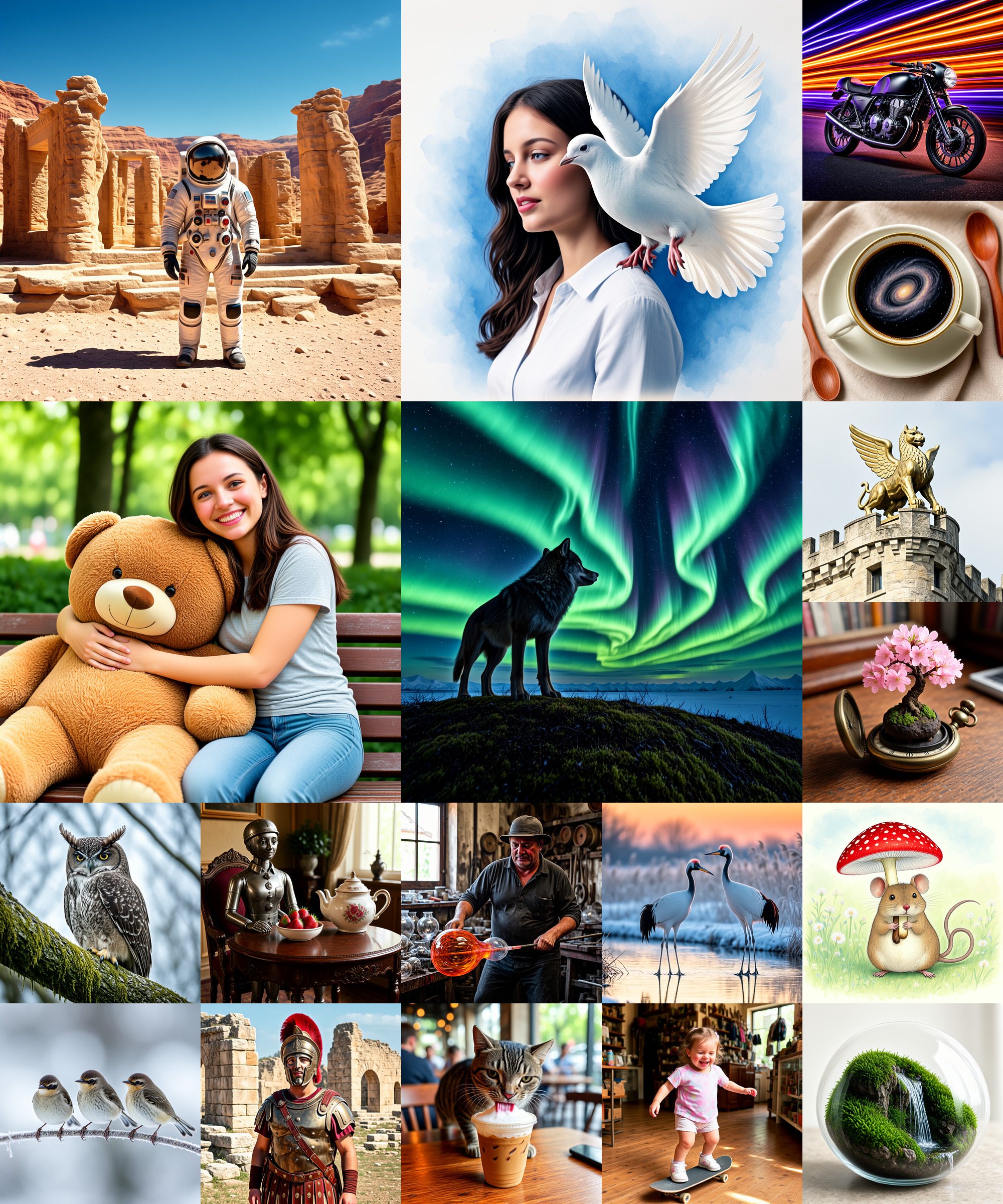}
\caption{\textbf{Base FLUX.3 (5.6B) aligned with \ours{}.}
We sample with 20 Euler steps at guidance 4. These images come from the 22.4 GPU-hour checkpoint, earlier than the 179.8 GPU-hour checkpoint in \cref{tab:main_fewstep}c.}
\label{fig:app_flux3}
\end{figure}

\twocolumn
\begingroup
\small
\balance
\setlength{\bibsep}{1.3pt plus 1pt minus 1pt}
\hyphenation{Khok-hu-lin}

\endgroup

\end{document}